\documentclass[lettersize,journal]{IEEEtran}
\usepackage{amsmath,amsfonts}
\usepackage[ruled,vlined]{algorithm2e}
\usepackage{array}
\usepackage{colortbl}
\usepackage[caption=false,font=normalsize,labelfont=sf,textfont=sf]{subfig}
\usepackage{textcomp}
\usepackage{stfloats}
\usepackage{url}
\usepackage{verbatim}
\usepackage{graphicx}
\usepackage{cite}
\usepackage{tabulary}
\usepackage[dvipsnames]{xcolor}
\usepackage{booktabs}
\usepackage{multirow}
\usepackage{cuted}
\usepackage{caption}
\usepackage[breaklinks,colorlinks]{hyperref}

\usepackage{xcolor}
\definecolor{BlueLight}{RGB}{95,135,180}
\definecolor{BlueMedium}{RGB}{55,105,160}
\definecolor{BlueDark}{RGB}{35,75,125}

\begin{document}

\title{Learning Robust Visual Grounding from Noisy Referring Expressions and Bounding Boxes }
\author{Haoran Zhu, 
Wen Yang,
Chang Xu, 
Ruixiang Zhang, 
Chengfeng Liu, 
Fang Xu, 
Gui-Song Xia
\thanks{H. Zhu, W. Yang, R. Zhang, and C. Liu are with the School of Electronic Information, Wuhan University, Wuhan, 430072 China. \emph{E-mail: \{zhuhaoran, yangwen, zhangruixiang, liuchengf \}@whu.edu.cn}}
\thanks{C. Xu is with the Environmental Computational Science and Earth Observation Laboratory, EPFL, Sion, Switzerland. \emph{E-mail: chang.xu@epfl.ch}}
\thanks{F. Xu and G-S. Xia are with the School of Artificial Intelligence, Wuhan University, Wuhan, 430072, China. \emph{E-mail: xufang, guisong.xia@whu.edu.cn}}
}

\markboth{Journal of \LaTeX\ Class Files,~Vol.~14, No.~8, August~2021}%
{Shell \MakeLowercase{\textit{et al.}}: A Sample Article Using IEEEtran.cls for IEEE Journals}


\maketitle

\begin{strip}
    \centering
    \vspace{-85pt}
    \includegraphics[width=\linewidth]{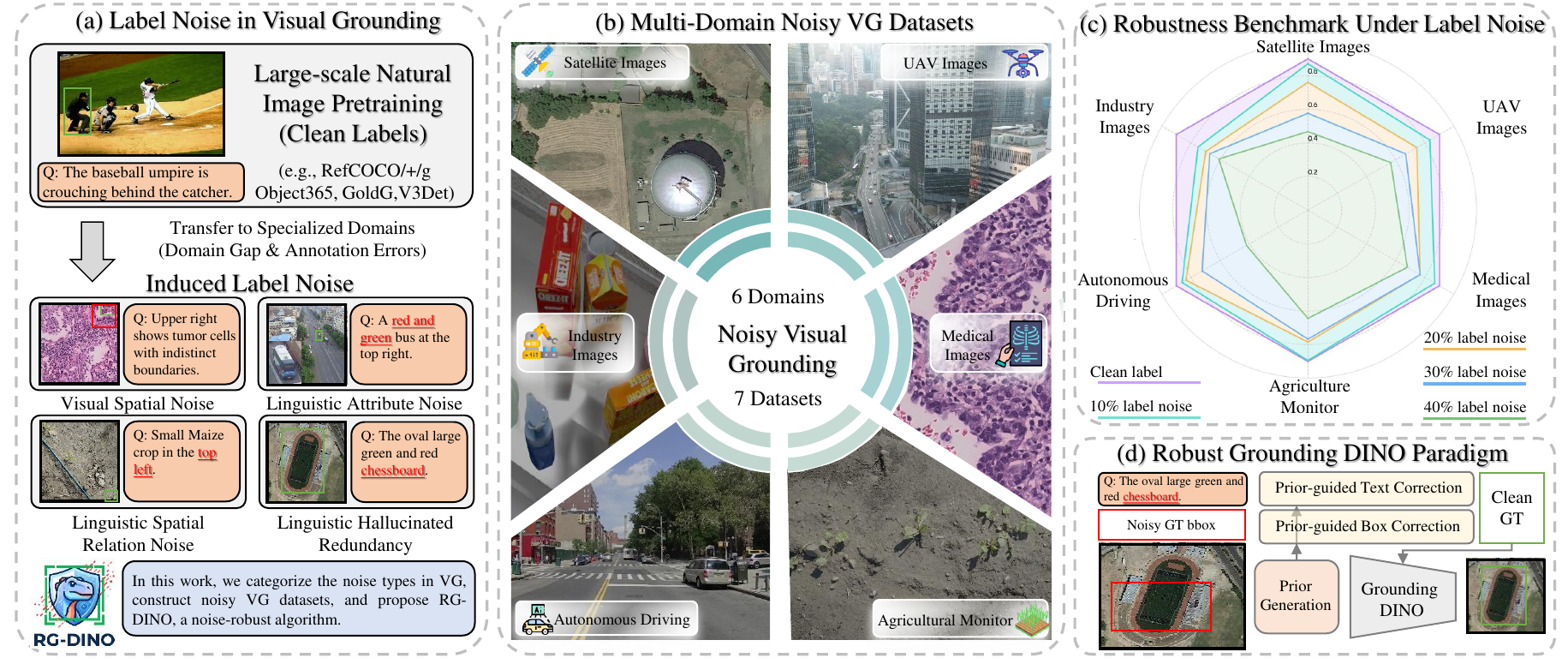}
    \captionof{figure}{Overview of our study on Robust Visual Grounding with Noisy Referring Expressions and Bounding Boxes. (a) Illustration of Visual Grounding amidst Label Noise, where grounding models pretrained on large-scale natural images may encounter imperfect linguistic and localization supervision when transferred to specialized domains.
    (b) The constructed noisy Visual Grounding benchmarks, covering seven datasets across six domains.
    (c) Analysis of the impact of label noise on existing grounding models, revealing substantial performance degradation and corrupted visual--language reasoning.
    (d) Overview of the proposed Robust Grounding DINO, which jointly addresses linguistic and localization noise through prior-guided correction.}
    \label{fig:first_figure}
    \vspace{0pt}
\end{strip}

\begin{abstract}
Visual Grounding (VG) aims to localize objects referred to by natural-language expressions. In specialized domains such as autonomous driving and medical imaging, VG provides an efficient way to connect domain-specific descriptions to image regions, supporting expert interpretation and decision-making. 
However, limited domain knowledge in vision–language models (VLMs) and human annotators usually lead to inaccurate descriptions and bounding boxes (\textit{i.e.}, label noise) in VG training data.
To systematically investigate this problem, we characterize label noise according to the visual and linguistic nature of grounding supervision, establishing a VG label noise benchmark across six specialized domains. 
Our analysis reveals that grounding models can still identify relevant object regions under noisy supervision, but misleading visual and linguistic information often leads to incorrect final predictions.
Motivated by this observation, we propose Robust Grounding DINO (RG-DINO), which exploits reliable visual and localization priors to mitigate linguistic and localization noise. Specifically, we extract visual priors from regions with strong responses to rectify corrupted linguistic representations and introduce causal verification to encourage effective use of these priors. Furthermore, we leverage the model's localization predictions to guide multiple-instance learning for refining noisy bounding boxes. Extensive experiments demonstrate the effectiveness and robustness of RG-DINO across six domains and under different noise levels. Moreover, on the naturally noisy RefCOCO/+/g datasets, RG-DINO improves grounding accuracy by up to 2.10\% and surpasses the baseline trained with manually reviewed annotations on four out of five test splits. Code and data will be released at \href{https://zhuhaoraneis.github.io/RGDINO/}{GitHub}.
\end{abstract}



\section{Introduction}
\label{intro}
\begin{figure}[t]
\centering
\includegraphics[width=\linewidth]{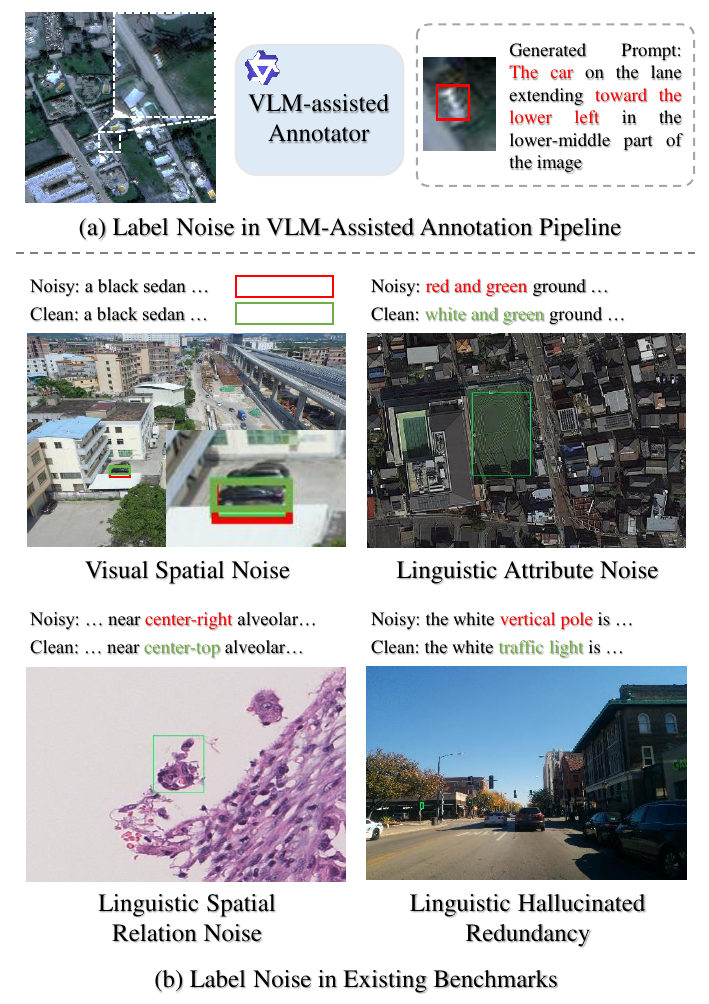}
\caption{(a) Annotation noise arising from VLM-assisted semi-automatic annotation pipelines.
(b) Examples of noisy annotations in existing Visual Grounding benchmarks. (\textit{i.e.}, AerialVG, DIOR-RSVG, RefPath, and SOREC)}
\label{fig:real_world_noise_dataset}
\end{figure}

\IEEEPARstart{V}{isual} Grounding (VG), closely related to Referring Expression Comprehension (REC) and Phrase Grounding (PG)~\cite{vg-survey_tpami2026,instanceVG_tpami2026,CDPIVG_tpami2024}, aims to localize image regions referred to by natural-language descriptions and serves as a fundamental task for evaluating fine-grained vision--language understanding~\cite{vg_survey_ijcv2026,grex_ijcv2026}. Benefiting from established benchmarks such as RefCOCO/+/g~\cite{refcoco_emnlp2014,refcocoplus_eccv2016,refcocog_cvpr2016} and recent methodological advances~\cite{oneref_neurips2024,gdino_eccv2024,qwen3vl_arxiv2025}, VG has achieved remarkable progress under the assumption of reliable annotations. 
However, large-scale VG annotation increasingly relies on VLM-assisted semi-automatic pipelines, particularly in specialized domains such as remote sensing~\cite{diorrsvg_tgrs2023,optrsvg_tgrs2024,aerialvg_iccv2025}, medical imaging~\cite{refpath_MICCAI2025}, autonomous driving~\cite{sorec_iccv2025}, agriculture~\cite{grefCW_eccv2026}, and industry~\cite{refgrasp_TASE2026}. In these domains, complex visual contexts and the need for expert knowledge pose significant challenges to accurate annotation. As illustrated in Fig.~\ref{fig:real_world_noise_dataset}(a), limited domain-specific knowledge can cause VLMs to generate incorrect spatial relations, erroneous attributes, and object category hallucinations. For instance, SOREC reports that manual inspection of its automatically generated test expressions reveals minor linguistic errors in 18.45\% of the expressions, despite their being sufficiently informative for target identification~\cite{sorec_iccv2025}. Annotation errors are also observed in carefully curated grounding benchmarks~\cite{refl4_cvprw2025}, as shown in Fig.~\ref{fig:real_world_noise_dataset}(b).\footnote{More examples of real-world label noise in Visual Grounding are provided in Appendix Section~I.} These observations motivate us to investigate a fundamental learning problem: \textbf{can VG models learn reliable vision--language correspondence from imperfect training annotations?}

To investigate this question, we first characterize label noise according to the dual nature of VG supervision: linguistic descriptions and visual localization annotations. Based on the semantic composition of referring expressions, we formulate linguistic noise involving corrupted attributes, incorrect spatial relations, and hallucinated content, together with visual spatial noise affecting bounding-box annotations. Following this taxonomy, we construct noisy benchmarks comprising seven datasets across six specialized domains (see Sec.~\ref{noisydataset}). Using Grounding DINO~\cite{gdino_eccv2024} as a representative state-of-the-art grounding framework, we systematically investigate how noisy training annotations affect the grounding pipeline. Grounding DINO employs a cross-modal encoder to identify potential object candidates and select corresponding queries, which then interact with both visual and textual features through a cross-modal decoder to produce final grounding predictions. Our analysis reveals that the encoder is relatively robust to label noise and can still retrieve target-relevant object candidates, while the decoder is more susceptible to corrupted linguistic guidance. Moreover, noisy supervision compromises positive-query assignment, further weakening localization learning. These observations suggest that the grounding model itself retains robust knowledge that can be exploited to correct imperfect supervision, rather than simply fitting the provided annotations. Detailed analyses are presented in Sec.~\ref{noisybenchmark}.

Motivated by these findings, we propose \textbf{Robust Grounding DINO (RG-DINO)}, which exploits the model's own predictions as priors to jointly mitigate linguistic and visual localization noise. For linguistic noise, we introduce Prior-Guided Text Correction (PTC), which uses encoder-selected object candidates as visual priors to rectify corrupted textual representations before decoding. This design is consistent with psycholinguistic evidence that humans naturally integrate visual context into language comprehension to resolve linguistic ambiguity~\cite{humanvlm_science1995}. To encourage text correction to genuinely benefit from visual evidence, we further introduce Causal Verification (CV), which masks target-related visual priors and encourages better grounding with intact priors than with masked priors or the original noisy text. For visual localization noise, we develop Prior-Guided Box Correction (PBC), which exploits the intrinsic regression robustness of the model~\cite{dntod_pr2026} to guide multiple-instance learning (MIL) for refining noisy bounding boxes. The refined supervision is further propagated to multiple positive queries through an auxiliary one-to-many assignment strategy, alleviating the assignment instability observed under noisy supervision. Together, these designs enable RG-DINO to exploit its relatively reliable visual knowledge for robust learning from imperfect annotations.
Extensive experiments across six specialized domains and different noise levels demonstrate that RG-DINO substantially alleviates the performance degradation caused by noisy training annotations while maintaining strong performance under clean supervision. On DIOR-RSVG, RG-DINO improves grounding accuracy by 6.40 percentage points under 40\% mixed noise, recovering 64\% of the performance lost. More importantly, on the naturally noisy RefCOCO/+/g datasets, RG-DINO achieves improvements of up to 2.10\%. These results demonstrate the effectiveness of RG-DINO in addressing both simulated and real-world label noise.

The main contributions of this work are summarized as follows:

\begin{itemize}
\item We systematically characterize linguistic and visual localization noise in VG and establish multi-domain noisy benchmarks for investigating learning under imperfect annotations. 

\item We reveal that encoder-selected object candidates remain relatively robust to label noise, whereas cross-modal decoding and positive-query assignment are more susceptible, providing insights into noise-resilient grounding model design.

\item We propose Robust Grounding DINO, which exploits the model's own visual and localization priors to jointly correct linguistic and localization supervision.

\end{itemize}

The remainder of this paper is organized as follows. Sec.~\ref{relatedwork} reviews related work. Sec.~\ref{noisydataset} introduces the proposed noise taxonomy and the construction protocols for noisy Visual Grounding data. Sec.~\ref{noisybenchmark} presents the robustness benchmark and analyzes the effects of different levels of noise. Sec.~\ref{method} describes the proposed RG-DINO framework, while Sec.~\ref{experiments} reports the experimental results. Sec.~\ref{discussion} discusses further observations, limitations, and potential future directions. Finally, Sec.~\ref{conclusion} concludes the paper.

\section{Related work}
\label{relatedwork}

\subsection{Visual Grounding} 
Visual Grounding (VG) aims to localize the image region referred to by a natural-language expression, requiring models to jointly understand visual content, linguistic semantics, and their fine-grained correspondence. As a fundamental task for evaluating vision-language understanding and localization, VG has been extensively studied from both dataset construction and grounding methodology perspectives.

\textbf{From the dataset perspective}. Early VG benchmarks primarily focus on natural images. ReferItGame~\cite{refcoco_emnlp2014} introduced large-scale referring expressions collected through human interaction, while Flickr30k Entities established dense phrase-to-region correspondences. RefCOCO, RefCOCO+, and RefCOCOg~\cite{refcocoplus_eccv2016, refcocog_cvpr2016} subsequently became the most widely adopted REC benchmarks, providing diverse expressions over MS-COCO~\cite{COCO_eccv2014} images. More recently, VG has expanded toward specialized domains, including Talk2Car~\cite{talk2car_emnlp2019} and SOREC~\cite{sorec_iccv2025} for autonomous-driving scenes, DIOR-RSVG~\cite{diorrsvg_tgrs2023} and OPT-RSVG~\cite{optrsvg_tgrs2024} for satellite imagery, AerialVG~\cite{aerialvg_iccv2025} and SkyFind~\cite{skyfind_tpami2026} for UAV imagery, RefPath~\cite{refpath_MICCAI2025} for pathology, gRef-CW~\cite{grefCW_eccv2026} for agriculture, and RefGrasp~\cite{refgrasp_TASE2026} for language-guided robotic manipulation. These datasets substantially broaden the visual distributions, linguistic concepts, and localization challenges considered by VG.

\textbf{From the method perspective}. VG methods have evolved from proposal-based cross-modal matching to end-to-end multimodal architectures. MAttNet~\cite{mattnet_cvpr2018} explicitly decomposes expressions into appearance, location, and relational cues, while TransVG~\cite{transvg_iccv2021} reformulates grounding as direct box regression with Transformer-based multimodal reasoning. Dynamic MDETR~\cite{dynamicmdetr_tpami2023} and Grounding DINO~\cite{gdino_eccv2024} further exploit large-scale grounded pretraining, and OneRef~\cite{oneref_neurips2024} learns visual--linguistic correspondence within a unified one-tower representation. Meanwhile, domain-specific methods increasingly incorporate dedicated priors to address specialized challenges: remote-sensing approaches model multi-scale objects and cluttered backgrounds, AerialVG~\cite{aerialvg_iccv2025} and AerialREC~\cite{skyfind_tpami2026} emphasizes spatial-relation reasoning, PKNet~\cite{refpath_MICCAI2025} injects pathology knowledge, Weed-VG~\cite{grefCW_eccv2026} addresses highly similar crop/weed instances, and PIZA~\cite{sorec_iccv2025} progressively zooms into extremely small targets in driving scenes.

These advances have extended VG from generic natural images to increasingly complex specialized domains. However, domain-specific annotation often requires expert knowledge, making linguistic and localization errors difficult to avoid. Different from prior work that mainly focuses on improving grounding accuracy, we study Robust Visual Grounding through noisy-data construction, robustness analysis, and noise-resilient model design.

\subsection{Learning with Label Noise}

Label noise refers to corrupted supervision introduced by annotation errors, ambiguity, crowdsourcing, or automatically generated labels, which can cause deep networks to memorize erroneous annotations and substantially degrade generalization~\cite{labelnoise_survey_tnnls2022}. Existing studies can be broadly grouped into two categories: noise-robust learning for purely visual tasks, including image classification, object detection, and semantic segmentation, and noise-robust learning for vision--language tasks, where corruption may additionally arise from linguistic or cross-modal supervision.

\textbf{For purely visual tasks}, learning with noisy labels has been extensively investigated. In image classification, MentorNet~\cite{mentornet_icml2018} learns a data-driven curriculum to down-weight unreliable samples, Co-teaching~\cite{coteaching_neurips2018} employs two networks to mutually select small-loss examples, GCE~\cite{gce_neurips2018} develops a noise-robust loss, and DivideMix~\cite{dividemix_iclr2020:} treats noisy-label learning as semi-supervised learning by dynamically separating clean and noisy samples. Similar ideas have subsequently been extended to object detection, where noise affects both category labels and object localization. Li et al.~\cite{cabbc_arxiv2020} alternately correct noisy categories and bounding boxes using objectness and detector predictions, while OA-MIL~\cite{oamil_eccv2022} and SSD-Det~\cite{ssddet_iccv2023} regard candidate boxes around an inaccurate annotation as a bag and selects reliable instances through multiple-instance learning. More recently, DN-TOD~\cite{dntod_pr2026} exploits class-aware prediction statistics and the detector's own regression tendency to correct class shifts and inaccurate boxes. For segmentation, ADELE~\cite{adele_cvpr2022} exploits the early-learning phenomenon to progressively correct noisy pixel annotations, while ELN~\cite{eln_cvpr2022} explicitly localizes unreliable pseudo-labeled pixels before optimization. These methods, however, primarily address corruption within visual supervision.

\textbf{Label noise in vision-language tasks} has received comparatively less attention. Zhang et al.~\cite{snlc_pr2023} were among the first to systematically study semantic noisy labels in VQA, introducing VQA-Noise and a Semantic Noisy Label Correction framework based on robust classification and contrastive objectives. Guo et al.~\cite{din_cvpr2025} further extended noisy-label learning to medical VQA, using diffusion-based answer refinement and dynamic noisy-label correction. For Visual Grounding, recent studies have begun to expose imperfections in existing supervision: Chen et al.~\cite{refl4_cvprw2025} manually audited RefCOCO/+/g and revealed non-negligible annotation errors, while pseudo-labeling and unsupervised REC methods~\cite{sgepc_emnlps2023, vurec_kbs2024} attempt to filter ambiguous or unreliable region--expression pairs. Nevertheless, these studies mainly focus on dataset auditing or weak/pseudo supervision rather than explicitly modeling and learning from visual and linguistic label noise.

Despite substantial progress in learning with noisy labels, noise in Visual Grounding remains underexplored. Existing methods rarely consider the joint effects of corrupted language and localization supervision on the grounding process. To the best of our knowledge, this work provides the first systematic study of Robust Visual Grounding under both linguistic and visual label noise, covering problem formulation, benchmarking, robustness analysis, and noise-resilient modeling.

\section{Problem Formulation and Dataset Construction}
\label{noisydataset}

\begin{figure*}[t]
\centering
\includegraphics[width=\linewidth]{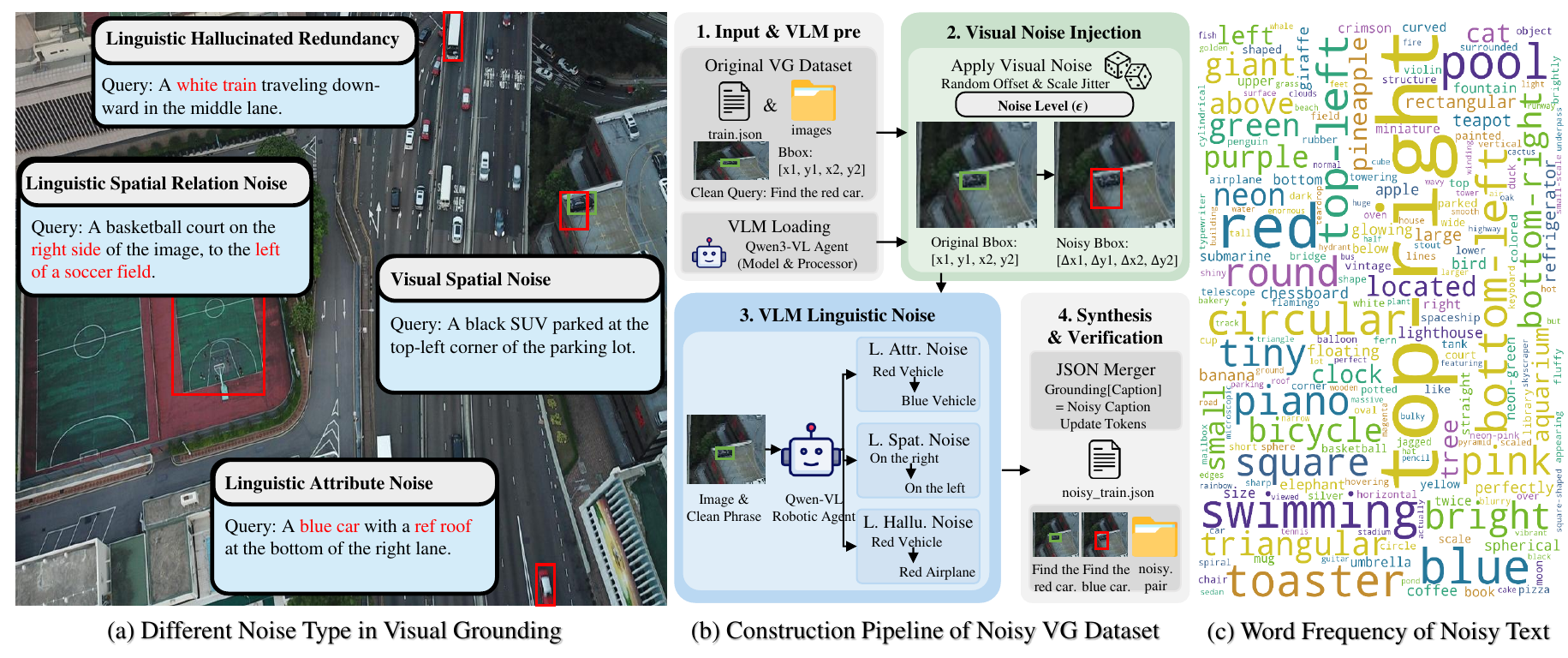}
\caption{Definition and construction of Noisy Visual Grounding datasets.
(a) Illustration of the four types of label noise considered in this work.
(b) Pipeline for constructing the proposed noisy Visual Grounding datasets.
(c) Word-cloud visualization of the corrupted linguistic annotations.}
\label{fig:noise_type}
\end{figure*}

Visual Grounding aims to localize the object referred to by a natural-language expression. Given an image $V$ and a referring expression $T$, a grounding model $f_{\theta}$ predicts the target bounding box as
\begin{equation}
\hat{B}=f_{\theta}(V,T).
\end{equation}
A clean training sample is denoted as $(V,T,B^{gt})$. In real-world annotation pipelines, however, errors may occur in either the linguistic description or the localization annotation, resulting in a noisy sample $(V,\widetilde{T},\widetilde{B})$.

To systematically characterize such noise, we revisit the composition of grounding supervision in existing REC datasets~\cite{refcoco_emnlp2014,refcocoplus_eccv2016,refcocog_cvpr2016,optrsvg_tgrs2024}. A referring expression typically conveys three types of target-related information: category identity, visual attributes, and spatial relations. While category identity specifies what to localize, attributes and spatial relations help distinguish the referred object from other instances of the same category. Errors in these cues, together with hallucinated linguistic content introduced during annotation, may weaken the correspondence between the expression and its referred region. Meanwhile, inaccurate bounding boxes directly corrupt spatial supervision~\cite{ssddet_iccv2023,dntod_pr2026}. Based on these distinct sources of annotation corruption, we define four representative types of label noise in VG, as illustrated in Fig.~\ref{fig:noise_type}(a).

\subsection{Noise Definition}

\paragraph{Visual Spatial Noise}
Visual Spatial Noise (VSN) represents inaccurate localization annotations caused by spatial deviations of the bounding box. Following the noisy-box simulation protocol in OA-MIL~\cite{oamil_eccv2022}, given a clean box $B^{gt}=(c_x,c_y,w,h)$, we generate its noisy counterpart as
\begin{equation}
\widetilde{B}
=
\left(
c_x+\Delta_x w,\;
c_y+\Delta_y h,\;
(1+\Delta_w)w,\;
(1+\Delta_h)h
\right),
\end{equation}
where
$\Delta_x,\Delta_y,\Delta_w,\Delta_h
\overset{\mathrm{i.i.d.}}{\sim}\mathcal{U}(-r_v,r_v)$
and $r_v$ controls the perturbation magnitude. VSN therefore simultaneously models annotation errors in object position and scale.

\paragraph{Linguistic Attribute Noise}
For linguistic noise, we conceptually decompose a referring expression into category identity $C$, visual attributes $\mathcal{A}$, and spatial relations $\mathcal{R}$:
\begin{equation}
    T=(C,\mathcal{A},\mathcal{R}).
\end{equation}
Linguistic Attribute Noise (LAN) corrupts one or more descriptive attributes while preserving the target category and spatial relation:
\begin{equation}
    \widetilde{T}_{\mathrm{LAN}}
    =
    \mathcal{G}
    \left(C,\widetilde{\mathcal{A}},\mathcal{R}\right),
    \qquad
    \widetilde{\mathcal{A}}\neq\mathcal{A},
\end{equation}
where $\mathcal{G}(\cdot)$ denotes linguistic realization. Typical corruptions involve color, shape, or scale, such as describing a ``small white airplane'' as a ``large white airplane''.

\begin{figure}[t]
\centering
\includegraphics[width=\linewidth]{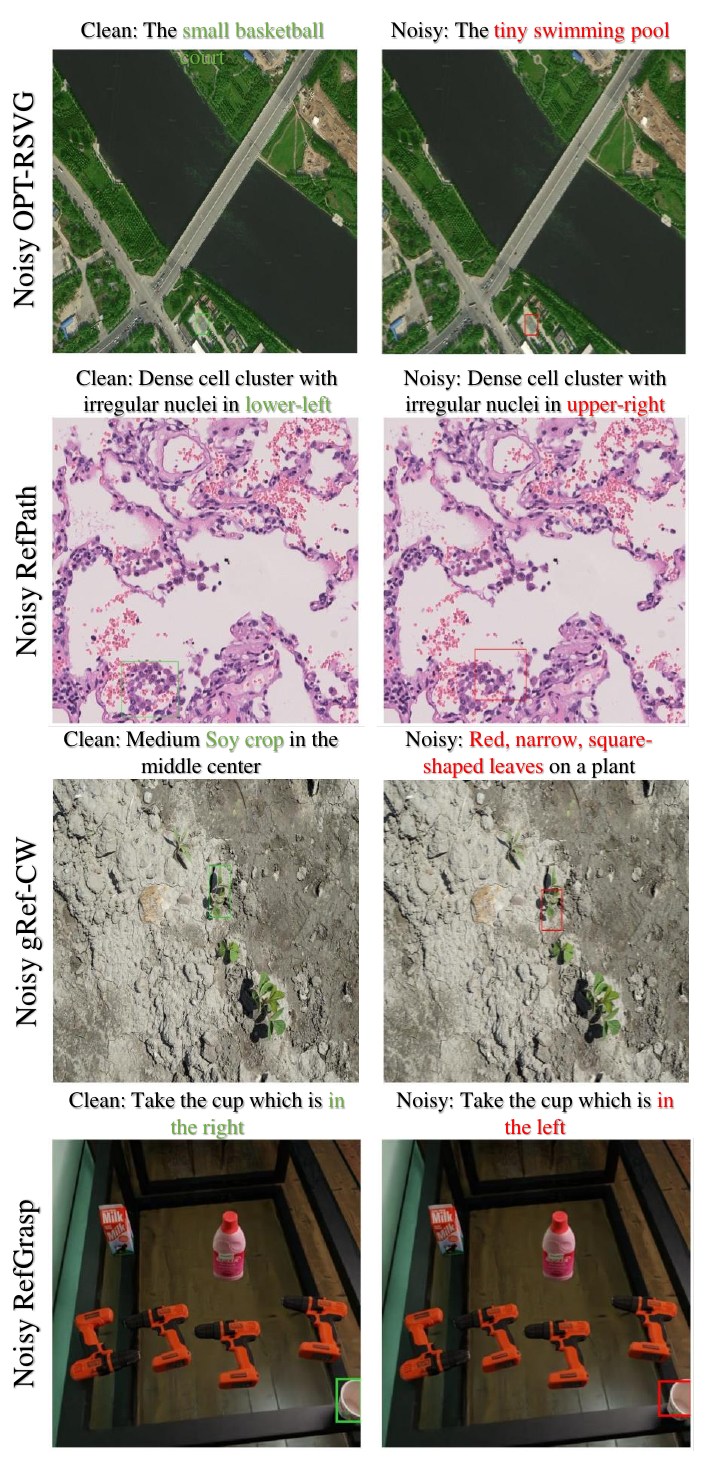}
\caption{Examples of the constructed noisy Visual Grounding datasets.
Different rows correspond to different datasets.
The first column shows the original clean annotations, while the second column presents the corresponding noisy annotations containing linguistic and visual localization noise.}
\label{fig:noise_dataset}
\end{figure}

\paragraph{Linguistic Spatial Relation Noise}
Linguistic Spatial Relation Noise (LSRN) corrupts the spatial information used to distinguish the target while retaining its category and attributes:
\begin{equation}
    \widetilde{T}_{\mathrm{LSRN}}
    =
    \mathcal{G}
    \left(C,\mathcal{A},\widetilde{\mathcal{R}}\right),
    \qquad
    \widetilde{\mathcal{R}}\neq\mathcal{R}.
\end{equation}
The corrupted relation may correspond to an absolute location, such as \textit{left/right} or \textit{top/bottom}, or a relative relation between the referred object and surrounding instances. Such noise is particularly harmful in scenes containing multiple visually similar objects.

\paragraph{Linguistic Hallucinated Redundancy}
Beyond localized semantic corruption, semi-automatic or VLM-assisted annotation may introduce hallucinated content that is inconsistent with the referred visual region. We define such noise as Linguistic Hallucinated Redundancy (LHR):
\begin{equation}
    \widetilde{T}_{\mathrm{LHR}}
    =
    \mathcal{C}_{\mathrm{LHR}}(T,H),
\end{equation}
where $H$ denotes hallucinated or irrelevant linguistic content. Unlike LAN and LSRN, which perturb specific semantic components, LHR introduces broader semantic inconsistency and may alter the meaning of the original referring expression.

\subsection{Noisy Dataset Construction}
\label{sec:noisy_dataset_construction}

Based on the above definitions, we formulate the VG noise space as
\begin{equation}
\Omega=
{
\mathrm{VSN},
\mathrm{LAN},
\mathrm{LSRN},
\mathrm{LHR}
}.
\end{equation}
As illustrated in Fig.~\ref{fig:noise_type}(b), our construction pipeline starts from the original annotation pair $(T_i,B_i^{gt})$ and introduces controlled corruption into the linguistic and localization annotations while preserving the original image $V_i$.

Specifically, for a predefined noise level $\rho$, VSN introduces random spatial perturbations to the bounding-box coordinates, with $\rho$ controlling the perturbation magnitude. For linguistic noise, we employ a multimodal large language model to generate corrupted referring expressions through noise-specific prompts. LAN is generated by estimating the visual attributes of the cropped target region and subsequently introducing incorrect attributes; LSRN exploits the full image and bounding-box coordinates to generate incorrect spatial relations; and LHR introduces semantically unrelated object descriptions.

To support both individual and mixed noise settings, we define a set of enabled noise types $S\subseteq\Omega$. For each enabled linguistic noise type $z$, its application is independently determined by
\begin{equation}
m_{i,z}\sim\mathrm{Bernoulli}(\rho),
\quad
z\in S\cap
{\mathrm{LAN},\mathrm{LSRN},\mathrm{LHR}}.
\end{equation}
In the mixed-noise setting, the corruption operators are sequentially applied in the order of VSN, LAN, LSRN, and LHR, allowing multiple types of annotation errors to coexist within the same sample.\footnote{The detailed construction algorithm and MLLM prompt templates are provided in Appendix Section~II.}

Following annotation corruption, the referring expressions and their corresponding positive text spans are updated accordingly. The resulting noisy VG dataset is formulated as
\begin{equation}
\widetilde{\mathcal{D}}_{\rho,S}
=
(V_i,\widetilde{T}_i,\widetilde{B}_i)
_{i=1}^{N}.
\end{equation}
We construct noisy training sets at four noise levels, i.e., $\rho\in{0.1,0.2,0.3,0.4}$, while keeping the evaluation sets unchanged to isolate the impact of noisy training supervision.

Representative examples of the constructed noisy annotations across different domains are presented in Fig.~\ref{fig:noise_dataset}. Furthermore, the word-cloud visualization in Fig.~\ref{fig:noise_type}(c) reveals that the introduced linguistic changes predominantly involve spatial relations, visual attributes such as color and scale, and object category information. These changes reflect representative annotation errors in VG, directly affecting the semantic and spatial cues essential for instance-level grounding.

\section{Noisy Benchmark}
\label{noisybenchmark}

\setlength{\tabcolsep}{3pt}
\begin{table*}[t]
\centering
\caption{Performance of Grounding DINO on the noisy visual grounding benchmark across different domains and noise levels. Blue subscripts indicate the absolute performance degradation relative to clean annotations.}
\label{table:noisy_benchmark}
\renewcommand{\arraystretch}{1.3}
\renewcommand{\tabcolsep}{1.0mm}
\resizebox{1.0\linewidth}{!}{
\begin{tabular}{c|l|l|l|c|ccccc}
    \toprule
    \multirow{2}{*}{ID} &
    \multirow{2}{*}{Method} &
    \multirow{2}{*}{Dataset} &
    \multirow{2}{*}{Domain} &
    \multirow{2}{*}{Pretrain} &
    \multicolumn{5}{c}{Noise Level} \\
    & & & & &
    Clean & 10\% Noise & 20\% Noise & 30\% Noise & 40\% Noise \\
    \midrule

    \#1 & \multirow{2}{*}{G-DINO} &
    \multirow{2}{*}{DIOR-RSVG~\cite{diorrsvg_tgrs2023}} &
    \multirow{2}{*}{Satellite Images} & N &
    \cellcolor{gray!20}73.30 &
    69.62$_{\textcolor{blue}{-3.68}}$ &
    51.56$_{\textcolor{blue}{-21.74}}$ &
    51.35$_{\textcolor{blue}{-21.95}}$ &
    50.93$_{\textcolor{blue}{-22.37}}$ \\

    \#2 & & & & Y &
    \cellcolor{gray!20}81.58 &
    81.07$_{\textcolor{blue}{-0.51}}$ &
    79.44$_{\textcolor{blue}{-2.14}}$ &
    76.18$_{\textcolor{blue}{-5.40}}$ &
    71.58$_{\textcolor{blue}{-10.00}}$ \\
    \cline{1-10}

    \#3 & \multirow{2}{*}{G-DINO} &
    \multirow{2}{*}{OPT-RSVG~\cite{optrsvg_tgrs2024}} &
    \multirow{2}{*}{Satellite Images} & N &
    \cellcolor{gray!20}34.53 &
    29.69$_{\textcolor{blue}{-4.84}}$ &
    21.93$_{\textcolor{blue}{-12.60}}$ &
    15.34$_{\textcolor{blue}{-19.19}}$ &
    9.20$_{\textcolor{blue}{-25.33}}$ \\

    \#4 & & & & Y &
    \cellcolor{gray!20}76.80 &
    75.36$_{\textcolor{blue}{-1.44}}$ &
    69.90$_{\textcolor{blue}{-6.90}}$ &
    60.79$_{\textcolor{blue}{-16.01}}$ &
    55.39$_{\textcolor{blue}{-21.41}}$ \\
    \cline{1-10}

    \#5 & \multirow{2}{*}{G-DINO} &
    \multirow{2}{*}{AerialVG~\cite{aerialvg_iccv2025}} &
    \multirow{2}{*}{UAV Images} & N &
    \cellcolor{gray!20}38.42 &
    26.62$_{\textcolor{blue}{-11.80}}$ &
    24.40$_{\textcolor{blue}{-14.02}}$ &
    24.18$_{\textcolor{blue}{-14.24}}$ &
    20.03$_{\textcolor{blue}{-18.39}}$ \\

    \#6 & & & & Y &
    \cellcolor{gray!20}50.12 &
    47.51$_{\textcolor{blue}{-2.61}}$ &
    44.00$_{\textcolor{blue}{-6.12}}$ &
    41.00$_{\textcolor{blue}{-9.12}}$ &
    36.94$_{\textcolor{blue}{-13.18}}$ \\
    \cline{1-10}

    \#7 & \multirow{2}{*}{G-DINO} &
    \multirow{2}{*}{RefPath~\cite{refpath_MICCAI2025}} &
    \multirow{2}{*}{Medical Images} & N &
    \cellcolor{gray!20}74.07 &
    73.96$_{\textcolor{blue}{-0.11}}$ &
    73.59$_{\textcolor{blue}{-0.48}}$ &
    70.85$_{\textcolor{blue}{-3.22}}$ &
    62.52$_{\textcolor{blue}{-11.55}}$ \\

    \#8 & & & & Y &
    \cellcolor{gray!20}85.62 &
    84.72$_{\textcolor{blue}{-0.90}}$ &
    81.89$_{\textcolor{blue}{-3.73}}$ &
    81.89$_{\textcolor{blue}{-3.73}}$ &
    79.43$_{\textcolor{blue}{-6.19}}$ \\
    \cline{1-10}

    \#9 & \multirow{2}{*}{G-DINO} &
    \multirow{2}{*}{gRef-CW~\cite{grefCW_eccv2026}} &
    \multirow{2}{*}{Agricultural Images} & N &
    \cellcolor{gray!20}76.89 &
    70.48$_{\textcolor{blue}{-6.41}}$ &
    69.36$_{\textcolor{blue}{-7.53}}$ &
    64.02$_{\textcolor{blue}{-12.87}}$ &
    61.76$_{\textcolor{blue}{-15.13}}$ \\

    \#10 & & & & Y &
    \cellcolor{gray!20}81.55 &
    81.36$_{\textcolor{blue}{-0.19}}$ &
    77.89$_{\textcolor{blue}{-3.66}}$ &
    77.33$_{\textcolor{blue}{-4.22}}$ &
    73.43$_{\textcolor{blue}{-8.12}}$ \\
    \cline{1-10}

    \#11 & \multirow{2}{*}{G-DINO} &
    \multirow{2}{*}{RefGrasp~\cite{refgrasp_TASE2026}} &
    \multirow{2}{*}{Industrial Images} & N &
    \cellcolor{gray!20}12.83 &
    11.68$_{\textcolor{blue}{-1.15}}$ &
    10.31$_{\textcolor{blue}{-2.52}}$ &
    10.34$_{\textcolor{blue}{-2.49}}$ &
    4.67$_{\textcolor{blue}{-8.16}}$ \\

    \#12 & & & & Y &
    \cellcolor{gray!20}90.58 &
    85.35$_{\textcolor{blue}{-5.23}}$ &
    83.48$_{\textcolor{blue}{-7.10}}$ &
    82.52$_{\textcolor{blue}{-8.06}}$ &
    80.33$_{\textcolor{blue}{-10.25}}$ \\
    \cline{1-10}

    \#13 & \multirow{2}{*}{G-DINO} &
    \multirow{2}{*}{SOREC~\cite{sorec_iccv2025}} &
    \multirow{2}{*}{Autonomous Driving} & N &
    \cellcolor{gray!20}15.28 &
    13.30$_{\textcolor{blue}{-1.98}}$ &
    8.91$_{\textcolor{blue}{-6.37}}$ &
    5.36$_{\textcolor{blue}{-9.92}}$ &
    6.94$_{\textcolor{blue}{-8.34}}$ \\

    \#14 & & & & Y &
    \cellcolor{gray!20}36.61 &
    34.47$_{\textcolor{blue}{-2.14}}$ &
    33.01$_{\textcolor{blue}{-3.60}}$ &
    27.02$_{\textcolor{blue}{-9.59}}$ &
    10.57$_{\textcolor{blue}{-26.04}}$ \\

    \bottomrule
\end{tabular}
}
\end{table*}
\setlength{\tabcolsep}{1.4pt}

\begin{figure*}[t]
\centering
\includegraphics[width=\linewidth]{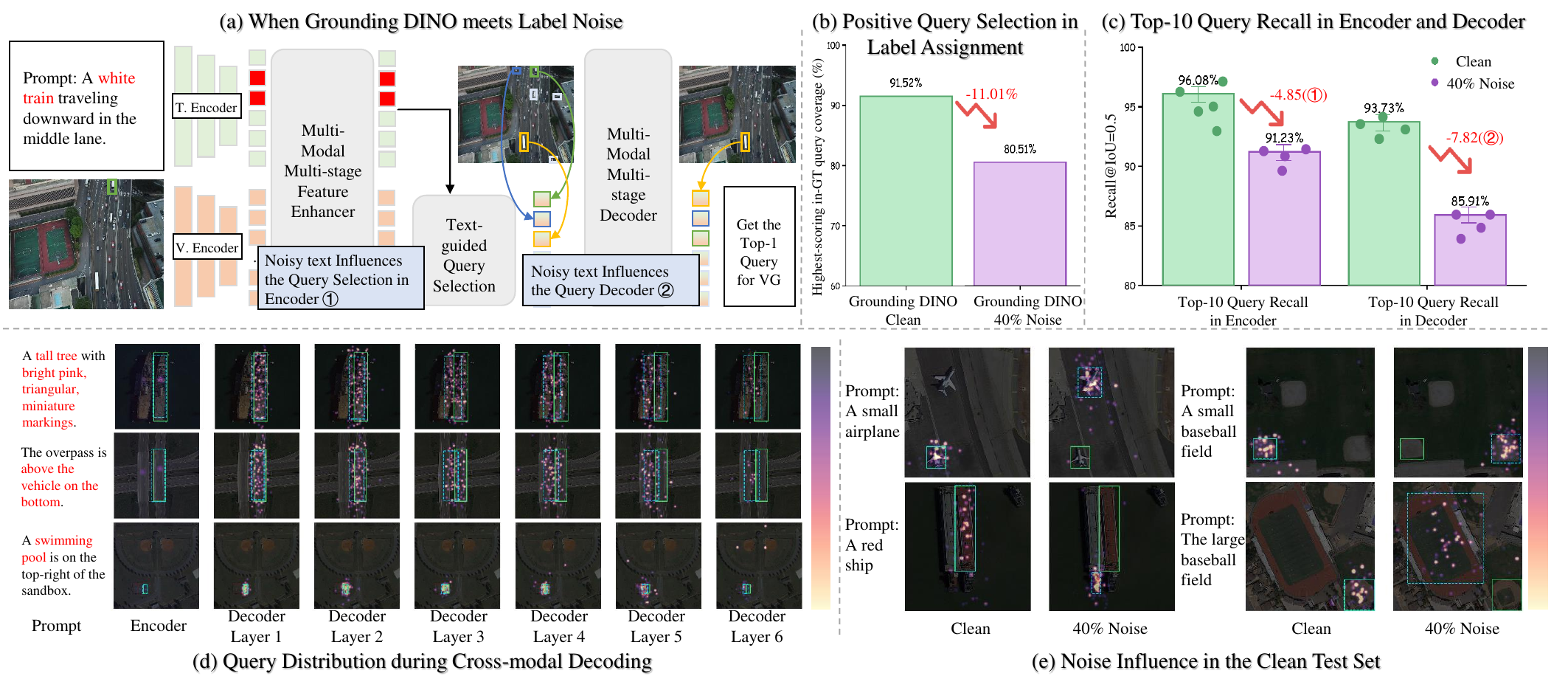}
\caption{Analysis of the impact of label noise on Grounding DINO. (a) Illustration of the main components affected by label noise, including the encoder and decoder. (b) Impact of label noise on positive-sample assignment in Grounding DINO. (c) Quantitative comparison of query recall in the encoder and decoder under different noise levels. (d) Evolution of the query distribution across successive decoder layers. (e) Impact of training on noisy annotations when evaluating on a clean test set.}
\label{fig:noise_influence}
\end{figure*}

To systematically investigate how label noise affects Visual Grounding, we construct noisy benchmarks following the protocol introduced in Sec.~\ref{noisydataset}. Specifically, four types of noise are mixed and injected into seven datasets spanning six specialized domains, including satellite domain (DIOR-RSVG and OPT-RSVG), UAV domain (AerialVG), medical domain (RefPath), agricultural domain (gRef-CW), industry domain (RefGrasp), and autonomous driving domain (SOREC). We employ Grounding DINO~\cite{gdino_eccv2024}, a state-of-the-art grounder, as the baseline to evaluate model robustness under different noise ratios and pretraining settings. The quantitative results and qualitative analyses are presented in Table~\ref{table:noisy_benchmark} and Fig.~\ref{fig:noise_influence}, respectively. From these experiments, we obtain the following observations.
\footnote{Further analyses and visualizations of the impact of label noise, including the effects of individual noise types, are provided in Appendix Section~III.}

\textbf{Label noise consistently degrades grounding performance.}
Across different datasets and domains, Grounding DINO exhibits clear performance degradation as the noise ratio increases. Under 40\% mixed noise, the largest performance drop reaches 26.04 points (\#14), while even the least affected setting still suffers a degradation of 6.19 points (\#8). Although the magnitude of degradation varies across datasets and domains, the overall trend remains consistent: noisy supervision substantially compromises grounding accuracy. 

\textbf{Large-scale pretraining improves not only accuracy but also noise robustness.}  
As shown in the clean setting of noisy benchmark, introducing pretraining (\textit{N} vs.~\textit{Y}) consistently improves grounding performance, confirming the benefit of large-scale pretrained representations. More importantly, pretraining substantially increases robustness to noisy supervision. Under 10\% noise, pretrained Grounding DINO suffers at most a 5.23-point performance drop (\#12), with the smallest degradation being only 0.19 points (\#1). In contrast, without pretraining, the performance drop can reach 11.80 points (\#5). Similar trends are consistently observed under 20--40\% noise.

\textbf{Noisy box Disturbs Positive-Sample Assignment.}
Beyond corrupting box regression targets, localization noise also affects the reliability of positive-sample assignment during training. To quantify this effect, we evaluate the assignment consistency. For each image--expression pair, we examine whether the assigned positive sample has the highest prediction score among all candidate samples located within the clean object region. As shown in Fig.~\ref{fig:noise_influence}(b), the assignment ratio decreases from 91.52\% under clean supervision to 80.51\% under 40\% mixed noise. 

\textbf{Noisy text has a limited influence on query selection but severely disrupts the decoding stage.} 
To identify where linguistic noise affects Grounding DINO, we analyze the evolution of object queries from encoder-based query selection to layer-by-layer refinement in the decoder, as illustrated in Fig.~\ref{fig:noise_influence}(c). After introducing noise, the Top-10 Query Recall at IoU$=0.5$ after encoder query selection decreases only from 96.08\% to 91.23\%, corresponding to a relatively moderate drop of 4.85 percentage points. This indicates that the encoder can still retrieve target-relevant object queries with high recall despite noisy supervision. However, after decoder refinement, the Top-10 Query Recall decreases from 93.73\% to 85.91\%, resulting in a larger degradation of 7.82 percentage points. These results suggest that noisy textual guidance primarily interferes with the subsequent cross-modal decoding process, progressively steering initially reliable object queries away from the correct target.

\textbf{The adverse effect of noisy text accumulates progressively during cross-modal decoding.} 
To further understand why linguistic noise affects the encoder and decoder differently, we visualize the evolution of object queries across successive decoder layers in Fig.~\ref{fig:noise_influence}(d). We observe that queries can still be successfully retrieved at the early stage. However, as noisy textual representations are repeatedly fused with visual queries through cross-modal interaction, these initially accurate queries gradually drift toward incorrect objects or spatial regions. In other words, the influence of noisy text is not necessarily catastrophic at the initial retrieval stage, but is progressively amplified through repeated text--image fusion. This accumulated semantic interference ultimately deteriorates both query refinement and localization accuracy.

\section{Method}
\label{method}

\subsection{Overview and Motivation}
\label{sec:method_overview}

\begin{figure*}[t]
\centering
\includegraphics[width=0.9\linewidth]{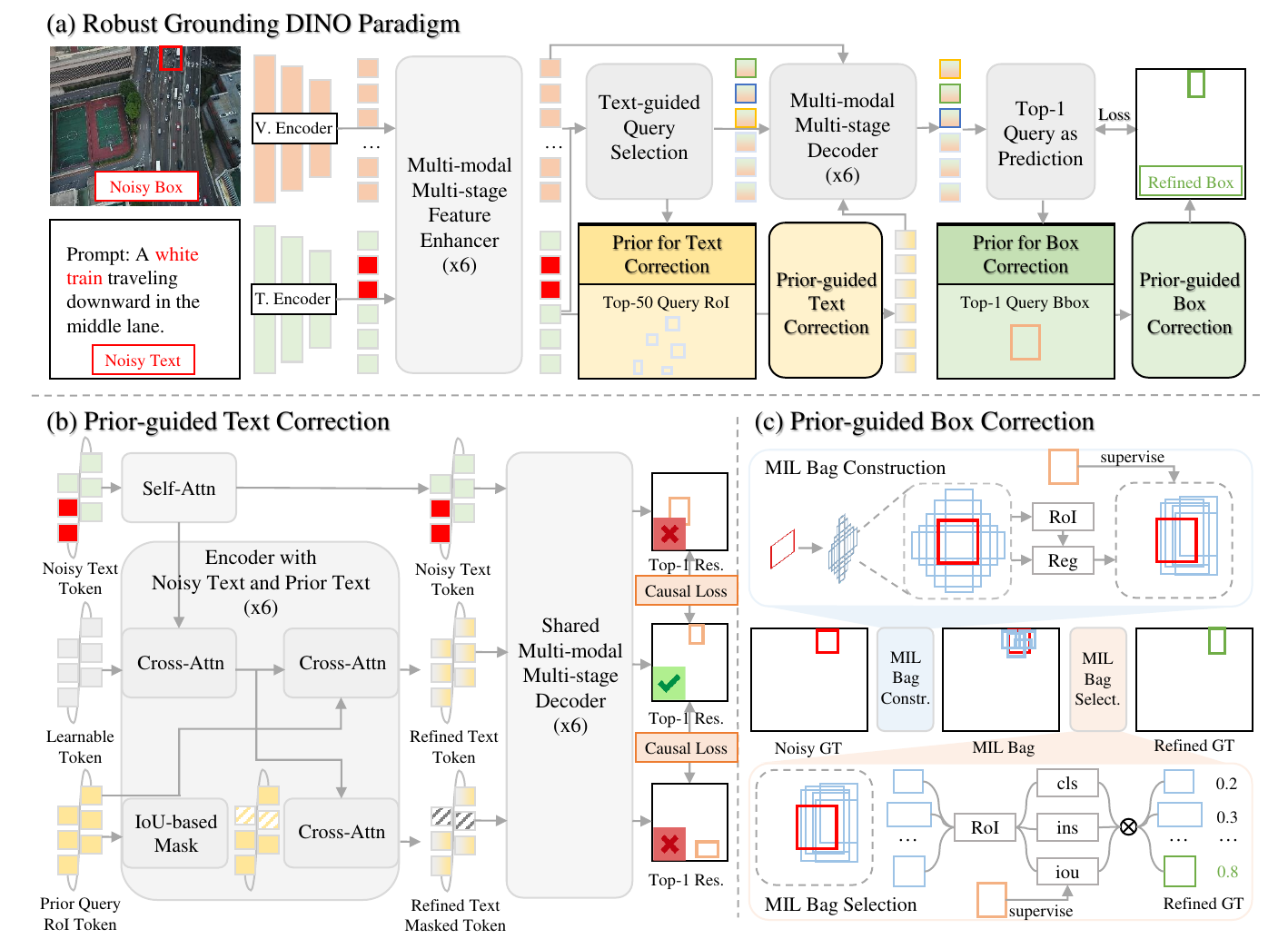}
\caption{Overview of the proposed Robust Grounding DINO (RG-DINO). The framework mainly consists of Prior-Guided Text Correction and Prior-Guided Box Correction, as illustrated in (b) and (c), respectively. (b) Prior-Guided Text Correction introduces learnable tokens to replace corrupted textual tokens and reconstruct a more robust textual representation for grounding. (c) Prior-Guided Box Correction uses the Top-1 query prediction as a localization prior to guide MIL-based bag refinement, thereby generating cleaner and more accurate bounding-box supervision.}
\label{fig:method}
\end{figure*}

As illustrated in Fig.~\ref{fig:method}, we propose \textbf{Robust Grounding DINO (RG-DINO)}, a noise-resilient grounding framework that exploits the model's own predictions as priors to correct imperfect training supervision. RG-DINO consists of two sequentially connected modules: \textbf{Prior-Guided Text Correction (PTC)} and \textbf{Prior-Guided Box Correction (PBC)}, which address linguistic and visual localization noise, respectively.

Motivated by the relative robustness of encoder-selected object candidates observed in Sec.~\ref{noisybenchmark}, PTC exploits these candidates as visual priors to rectify corrupted textual representations before decoding. This design is also consistent with the human ability to integrate visual context into language comprehension~\cite{humanvlm_science1995}. Causal Verification (CV) is further introduced to encourage effective text correction conditioned on visual evidence. Following linguistic correction, PBC leverages the resulting decoder predictions as localization priors to guide multiple-instance learning (MIL)~\cite{oamil_eccv2022} for refining noisy bounding boxes, motivated by the intrinsic regression robustness of models trained under imperfect supervision~\cite{point_teacher,dntod_pr2026}. The refined boxes then provide additional localization supervision through one-to-many assignment. Together, PTC and PBC progressively exploit the model's own knowledge to mitigate linguistic and localization noise during training.

\subsection{Prior-Guided Text Correction}
\label{sec:PTC}

\subsubsection{Candidate Visual Prior Construction}
We first retain the original image backbone, language encoder, multimodal encoder, and query-selection mechanism of Grounding DINO.
Let $F^{pre}=\{F^{pre}_{l}\}_{l=1}^{L_v}$ denote the multi-scale visual features before the multimodal encoder and $T_0$ denote the projected BERT features.
The Grounding DINO encoder produces the visual memory $M^I$ and contextualized text representation $T_E$:
\begin{equation}
    (M^I,T_E)
    =
    \mathrm{Enc}_{\mathrm{GDINO}}
    (F^{pre},T_0),
    \label{eq:gdino_encoder}
\end{equation}
where $M^I\in\mathbb{R}^{N_v\times d}$ and
$T_E\in\mathbb{R}^{L\times d}$ denote the encoded visual and textual features, respectively.

Grounding DINO subsequently predicts token-level matching logits
$z^{enc}_{it}$ for each encoder proposal.
We follow its native query-selection rule and rank proposals according to
\begin{equation}
    s_i^{enc}
    =
    \max_{t}z^{enc}_{it}.
    \label{eq:encoder_query_score}
\end{equation}
The original Top-$Q$ queries are retained for subsequent decoding, while the first $K_v$ high-confidence proposals are additionally selected as visual priors:
\begin{equation}
    \mathcal{P}
    =
    \mathrm{TopK}_{K_v}
    \left(
    \{s_i^{enc}\}
    \right),
    \qquad K_v=50.
    \label{eq:visual_prior_selection}
\end{equation}
Importantly, these candidates are selected before text correction and are not obtained using clean ground-truth boxes.

For each selected proposal $b_i^{enc}$, we extract its appearance representation from the pre-encoder feature level: 
$R_i=\mathrm{RoIAlign}\left(F^{pre}_{1},b_i^{enc}\right)$. We further encode its spatial information as $P_i^{R}=\mathrm{MLP}\left(b_i^{enc}\right)$. Therefore, each prior contains both target appearance $R_i$ and spatial information $P_i^{R}$.

\subsubsection{Prior-Guided Text Generation}

Given the contextualized textual representation $T_E$ and the candidate visual priors $R$ with their positional embeddings $P^R$, where
$R=\{R_i\}_{i=1}^{K_v}$ and
$P^R=\{P_i^R\}_{i=1}^{K_v}$,
our objective is to reconstruct a textual representation that preserves reliable linguistic semantics while mitigating corrupted information. To this end, we introduce a three-stream interaction module consisting of a source-text stream, a visual-prior stream, and a learnable prior-query stream, as illustrated in Fig.~\ref{fig:method}(b).

Specifically, given a textual sequence of length $L$, we initialize the three streams as
\begin{equation}
S^{(0)}=T_E,\quad
R^{(0)}=R,\quad
P^{(0)}=E_P[1:L],
\label{eq}
\end{equation}
where $E_P\in\mathbb{R}^{L_{\max}\times d}$ denotes a learnable token table, and the first $L$ tokens are selected to match the length of the source text.

At each interaction layer $\ell$, the three streams independently perform self-attention to enhance their contextual representations, yielding $\bar{S}^{(\ell)}$, $\bar{R}^{(\ell)}$, and $\bar{P}^{(\ell)}$, respectively. The learnable prior tokens then sequentially acquire linguistic semantics and complementary visual evidence through two cross-attention operations:
\begin{equation}
\begin{aligned}
P_T^{(\ell)}
&=
\mathrm{CA}
\left(
\underbrace{\bar{P}^{(\ell)}}_{\text{Prior Queries}},
\underbrace{\bar{S}^{(\ell)},\bar{S}^{(\ell)}}
_{\text{Noisy Text Features}}
\right),\\[6pt]
P_R^{(\ell)}
&=
P_T^{(\ell)}
+
\mathrm{CA}
\left(
\underbrace{P_T^{(\ell)}}_{\text{Text-aware Prior}},
\underbrace{\bar{R}^{(\ell)}+P^R,\bar{R}^{(\ell)}}
_{\text{Visual Priors}}
\right).
\end{aligned}
\label{eq:prior_guided_interaction}
\end{equation}
where $\mathrm{CA}(Q,K,V)$ denotes cross-attention with query, key, and value, respectively. The first interaction extracts semantic information from the source text, while the second incorporates the appearance and spatial information of candidate objects to recalibrate potentially corrupted linguistic semantics. The resulting prior tokens are further updated through a feed-forward network:
\begin{equation}
P^{(\ell+1)}
=
P_R^{(\ell)}
+
\mathrm{FFN}(P_R^{(\ell)}).
\label{eq}
\end{equation}

Through $L_P$ successive interaction layers, the learnable prior tokens progressively integrate linguistic and visual information, yielding the corrected textual representation:
\begin{equation}
T_P=P^{(L_P)},
\qquad L_P=6.
\label{eq}
\end{equation}
For clarity, standard normalization and internal stream-update operations are omitted from the above formulations.\footnote{The complete layer-wise architecture and detailed formulations of the three-stream interaction module are provided in Appendix Section~IV.}

Rather than explicitly regenerating referring expressions, PTC reconstructs textual features in the continuous representation space while preserving the original sequence length. The corrected representation $T_P$ subsequently replaces $T_E$ as the textual input to the Grounding DINO decoder:
\begin{equation}
H_P=\mathrm{Dec}(Q,M^I,T_P),
\label{eq}
\end{equation}
where $Q$ denotes the object queries selected by the original query-selection mechanism. During training, we additionally retain an original-text branch that processes $T_E$ using the same object queries, visual memory, and shared decoder parameters. Consequently, linguistic correction is performed between query selection and decoding without requiring an additional encoder pass.

\subsubsection{Causal Verification}
\label{sec:Causal_Verification}

Although PTC introduces visual priors into text generation, conventional grounding supervision alone does not explicitly constrain whether the corrected representation benefits from these priors. We therefore introduce Causal Verification to encourage effective text correction conditioned on target-related visual evidence.

Specifically, in addition to the prior-guided and original-text branches, we construct a masked-prior branch by masking visual candidates that spatially overlap with the annotated target. The remaining visual priors and the original text are then processed by the same text generation module to produce a masked-prior textual representation $T_M$. All three textual representations are subsequently processed by the shared Grounding DINO decoder, allowing their grounding performance to be compared under different textual and visual-prior conditions.

Let $c_P^\ell$, $c_O^\ell$, and $c_M^\ell$ denote the matching classification losses of the prior-guided, original-text, and masked-prior branches at decoder layer $\ell$, respectively. Effective visual-prior-guided correction should achieve lower grounding losses than both the original and masked counterparts. We therefore formulate the verification objective as
\begin{equation}
\mathcal{L}_{\mathrm{CV}}
=
\mathcal{L}_{\mathrm{CV}}^{O}
+
\mathcal{L}_{\mathrm{CV}}^{M},
\label{eq}
\end{equation}
where the two terms share the following relative-margin formulation:
\begin{equation}
\mathcal{L}_{\mathrm{CV}}^{X}
=
\frac{\lambda_C}{L_D}
\sum_{\ell=1}^{L_D}
\frac{
[\eta c_P^\ell-c_X^\ell]{+}
}{
\max(|\operatorname{sg}(\eta c_P^\ell)|,\epsilon)
},
\quad X\in{O,M},
\label{eq}
\end{equation}
where $[x]{+}=\max(0,x)$, $\eta$ controls the relative margin, and $\operatorname{sg}(\cdot)$ denotes the stop-gradient operator.

By encouraging lower grounding losses with intact visual priors than with masked priors or the original noisy text, CV promotes both the effectiveness of linguistic correction and its dependence on target-related visual evidence.

\subsection{Prior-Guided Box Correction}
\label{sec:pbc}

\subsubsection{Prediction Prior Selection}

Although MIL can alleviate inaccurate box supervision by searching among multiple candidate regions, conventional MIL still relies heavily on the geometry of the noisy annotation when constructing and evaluating proposals.
Inspired by previous observations that detector predictions can remain relatively stable under imperfect localization supervision~\cite{point_teacher, dntod_pr2026}, we propose to use the model's own localization prediction as an additional prior.

Specifically, we use the final matching predictions of the prior-guided decoder branch.
Let $b_q^{P}$ and $z_{qt}^{P}$ denote the predicted box and token-level logits of query $q$.
For the $j$-th noisy annotation, let $A_{jt}\in\{0,1\}$ denote its token positive map.
We first compute a phrase-aware confidence score
\begin{equation}
    u_{qj}
    =
    \frac{
    \sum_t
    \sigma(z_{qt}^{P})A_{jt}
    }{
    \max
    \left(
    \sum_t A_{jt},
    \epsilon
    \right)
    }.
    \label{eq:phrase_score}
\end{equation}

To avoid selecting predictions that are semantically plausible but spatially unrelated, we restrict the prediction candidates by
\begin{equation}
    \mathcal{C}_j
    =
    \left\{
    q\mid
    \operatorname{IoU}
    \left(
    b_q^{P},
    \widetilde b_j
    \right)
    >
    \delta
    \right\},
    \qquad
    \delta=0.2.
    \label{eq:box_prior_candidates}
\end{equation}
The localization prior for the $j$-th target is then selected as
\begin{equation}
    f_j
    =
    b^P_{
    \arg\max_{q\in\mathcal{C}_j}
    u_{qj}}.
    \label{eq:prediction_prior}
\end{equation}
If no valid prediction exists, we fall back to $f_j=\widetilde b_j$.
Importantly, $f_j$ is detached from the main detection graph and is used only as guidance for box correction.

\subsubsection{Prediction-Guided MIL Refinement}

For every noisy box $\widetilde b_j$, we construct a positive proposal bag $\mathcal{B}_j=\left\{b_{jk}\right\}_{k=1}^{K_b}$ ($K_b=125$)
by combining multiple scale perturbations and spatial shifts around the noisy annotation~\cite{ssddet_iccv2023}.
We additionally sample background proposals as negative instances.

Different from directly performing MIL selection on these noisy-centered candidates, we first use the prediction prior $f_j$ to calibrate their geometry.
For proposal $b_{jk}$, a regression head predicts an offset $d_{jk}$ whose target is $d_{jk}^{*}=\operatorname{DeltaEncode}\left(b_{jk},f_j\right)$.
The corresponding regression objective is
\begin{equation}
    \mathcal{L}_{\mathrm{reg}}
    =
    \frac{
    \sum_{j,k}
    v_{jk}
    \operatorname{SmoothL1}
    \left(
    d_{jk},d_{jk}^{*}
    \right)
    }{
    \max
    \left(
    \sum_{j,k}v_{jk},1
    \right)
    },
    \label{eq:mil_reg_loss}
\end{equation}
where $v_{jk}$ indicates whether the proposal is valid.

The refined proposal is obtained by
\begin{equation}
    b'_{jk}
    =
    \operatorname{DeltaDecode}
    \left(
    b_{jk},d_{jk}
    \right).
    \label{eq:proposal_refinement}
\end{equation}
We then re-extract RoI features from $b'_{jk}$ rather than reusing the features of the original proposal.
This ensures that subsequent MIL scoring is performed on the corrected spatial regions.

Let $h_{jk}$ denote the RoI feature of $b'_{jk}$ and $\bar{T}_P=\operatorname{sg}(T_P)$ denote the detached
prior-guided text. We employ two text-conditioned branches
to estimate classification and instance-selection scores,
which are further aggregated to obtain the bag-level
grounding probability:
\begin{flalign}
&\left\{
\begin{aligned}
    z^{cls}_{jkt}
    &= \exp(\gamma_c)
    \left\langle W_c h_{jk},\bar{T}_{P,t}\right\rangle,
    & p^{cls}_{jkt}
    &= \sigma(z^{cls}_{jkt}),\\
    z^{ins}_{jkt}
    &= \exp(\gamma_i)
    \left\langle W_i h_{jk},\bar{T}_{P,t}\right\rangle,
    & p^{ins}_{jkt}
    &= \operatorname{Softmax}_{k}(z^{ins}_{jkt}),\\
    p^{bag}_{jt}
    &= \sum_k p^{cls}_{jkt}p^{ins}_{jkt}.
\end{aligned}
\right. &&
\label{eq:mil_probability}
\end{flalign}
where $\gamma_c$ and $\gamma_i$ are learnable scaling factors.
The classification branch estimates the token-level matching
confidence of each proposal, while the instance-selection
branch determines its relative contribution within the bag.
A focal loss is applied to $p^{bag}_{jt}$ using the token positive map $A_{jt}$ to get $L_{bag}$, while sampled negative proposals are supervised as background.

Beyond semantic relevance, we estimate the localization quality 
of each proposal with respect to the prediction prior $f_j$.
Specifically, the IoU-quality branch is supervised by the 
geometric overlap between the refined proposal and the prediction 
prior, and its output is normalized to $[0,1]$:
\begin{flalign}
&\left\{
\begin{aligned}
    y^{iou}_{jk}
    &=
    2\operatorname{IoU}
    \left(b'_{jk},f_j\right)-1,\\[4pt]
    \mathcal{L}_{iou}
    &=
    \frac{
    \sum_{j,k}v'_{jk}
    \operatorname{SmoothL1}(a_{jk},y^{iou}_{jk})
    }{
    \max(\sum_{j,k}v'_{jk},1)
    },\\[4pt]
    q_{jk}
    &=
    \operatorname{clip}(0.5+0.5a_{jk},0,1).
\end{aligned}
\right. &&
\label{eq:iou_quality}
\end{flalign}
where $a_{jk}$ denotes the predicted localization quality,
$v'_{jk}$ indicates proposal validity, and $q_{jk}$ represents
the normalized quality score.

For proposal selection, we aggregate the token-level 
classification and instance-selection probabilities over 
the positive phrase, and combine them with the estimated 
localization quality:
\begin{flalign}
&\left\{
\begin{aligned}
    \bar{p}^{cls}_{jk}
    &=
    \frac{\sum_t p^{cls}_{jkt}A_{jt}}
    {\max(\sum_t A_{jt},\epsilon)},
    \quad \bar{p}^{ins}_{jk}
    =
    \frac{\sum_t p^{ins}_{jkt}A_{jt}}
    {\max(\sum_t A_{jt},\epsilon)},\\[4pt]
    s_{jk}
    &=
    v'_{jk}
    \bar{p}^{cls}_{jk}
    \bar{p}^{ins}_{jk}
    q_{jk}.
\end{aligned}
\right. &&
\label{eq:proposal_final_score}
\end{flalign}
where $A_{jt}$ denotes the positive token map.
The resulting score jointly reflects semantic confidence,
relative instance relevance, and localization quality,
favoring proposals that are both semantically relevant
and geometrically reliable with respect to the prediction prior.

We select the Top-$K_m$ proposals and merge them using normalized scores:
\begin{equation}
    b_j^{MIL}
    =
    \sum_{k\in\mathcal{K}_j}
    \frac{s_{jk}}
    {\sum_{r\in\mathcal{K}_j}s_{jr}+\epsilon}
    b'_{jk},
    \qquad
    |\mathcal{K}_j|\leq K_m,
    \label{eq:mil_merge}
\end{equation}
where $K_m=7$.
To avoid excessive drift caused by unreliable early predictions, the final refined annotation is conservatively interpolated with the original noisy box:
\begin{equation}
    \widehat b_j
    =
    (1-\alpha)\widetilde b_j
    +
    \alpha b_j^{MIL},
    \qquad
    \alpha=0.7.
    \label{eq:final_refined_box}
\end{equation}

The MIL correction objective is
\begin{equation}
    \mathcal{L}_{\mathrm{MIL}}
    =
    \lambda_{bag}\mathcal{L}_{bag}
    +
    \lambda_{iou}\mathcal{L}_{iou}
    +
    \lambda_{reg}\mathcal{L}_{reg},
    \label{eq:mil_total}
\end{equation}
where
$\lambda_{bag}=10$,
$\lambda_{iou}=10$, and
$\lambda_{reg}=0.01$.

\subsubsection{Refined Localization Supervision}

Rather than replacing the original noisy annotations, we retain them and use the corrected boxes
$\widehat{\mathcal{B}}=\{\widehat b_j\}_{j=1}^{G}$
as additional localization supervision. This preserves the original training objective while avoiding direct reliance on potentially unstable self-corrected targets.

Specifically, we employ an independent one-to-many Hungarian assignment for the refined annotations. For query $q$ and refined target $j$, the matching cost is
\begin{equation}
    \mathcal{C}_{qj}
    =
    2\mathcal{C}_{focal}(q,A_j)
    +
    5\mathcal{C}_{L1}(q,\widehat b_j)
    +
    2\mathcal{C}_{GIoU}(q,\widehat b_j).
    \label{eq:refined_matching}
\end{equation}
Motivated by the positive-assignment analysis in Sec.~\ref{noisybenchmark}, which shows that noisy boxes substantially disturb reliable query assignment, we assign each refined target to at most $k=5$ competitive queries. This one-to-many strategy helps propagate the corrected supervision to more reliable positives and reduces sensitivity to a single noisy match. The refined supervision is applied to the encoder, prior-text decoder, and original-text decoder predictions:
\begin{equation}
    \mathcal{L}_{ref}
    =
    \mathcal{L}_{enc}
    (\widehat{\mathcal{B}})
    +
    \sum_{\ell=1}^{L_D}
    \left[
    \mathcal{L}^{match}_{P,\ell}
    (\widehat{\mathcal{B}})
    +
    \mathcal{L}^{match}_{O,\ell}
    (\widehat{\mathcal{B}})
    \right].
    \label{eq:refined_loss}
\end{equation}
The refined targets are detached and used only as auxiliary supervision; they do not replace the original noisy targets in the standard Grounding DINO and denoising objectives.

\subsection{Overall Training Objective}
\label{sec:overall_objective}

RG-DINO preserves the original noisy supervision of Grounding DINO, including encoder supervision, decoder matching losses, and denoising training.
Let $\mathcal{L}_{base}$ denote these original detection objectives for the prior-guided and original branches.
The overall training objective is
\begin{equation}
    \mathcal{L}
    =
    \mathcal{L}_{base}
    +
    \mathcal{L}_{CV}
    +
    \mathcal{L}_{MIL}
    +
    \mathcal{L}_{ref}.
    \label{eq:overall_loss}
\end{equation}

During training, the multimodal encoder and native query-selection procedure are executed only once, while the shared decoder is evaluated using the prior-guided, original, and masked textual representations for different supervision objectives.
During inference, only the main prior-guided path is retained:
\begin{equation}
    (V,T)
    \rightarrow
    \mathrm{Encoder}
    \rightarrow
    \mathrm{Query\ Selection}
    \rightarrow
    \mathrm{PTC}
    \rightarrow
    \mathrm{Decoder},
\end{equation}
and the MIL-based box correction branch is not required.

\section{Experiments}
\label{experiments}

\setlength{\tabcolsep}{3pt}
\begin{table*}[t]
\centering
\caption{Comparison on DIOR-RSVG under different mixed-noise ratios.
    All results are reported using $\mathrm{Pr}@0.5$ (\%).
    ``Text Corr.'' and ``Box Corr.'' denote Prior-Guided Text Correction and Prior-Guided Box Correction, respectively.
    The best results are highlighted in bold.}
\label{table:main_results_dior_rsvg}
\renewcommand{\arraystretch}{1.2}
\renewcommand{\tabcolsep}{4pt}
\resizebox{0.8\linewidth}{!}{
\begin{tabular}{lcccccc}
        \toprule
        \multirow{2}{*}{Method} & \multirow{2}{*}{Backbone} & \multirow{2}{*}{Clean} & \multicolumn{4}{c}{Noise Level} \\
         &  &  & 10\% & 20\% & 30\% & 40\% \\
        \midrule

        PolyFormer~\cite{polyformer_cvpr2023}
        & Swin-B+BERT
        & 74.21 & 71.22 & 67.46 & 61.69 & 53.34 \\

        LQVG~\cite{lqvg_tgrs2024}
        & ResNet50+BERT
        & 78.80 & 77.77 & 73.92 & 66.56 & 54.29 \\

        \midrule

        Qwen3.5-VL-4B~\cite{qwen3vl_arxiv2025}
        & ViT+Qwen
        & 80.27 & 80.13 & 78.09 & 71.65 & 50.82 \\

        WeDetect-4B~\cite{wedetect_cvpr2026}
        & ViT+Qwen
        & 57.22 & 55.78 & 53.27 & 48.80 & 35.46 \\

        GroundingPI~\cite{groundingpi_arxiv2026}
        & ViT+Qwen
        & 81.65 & 81.81 & 77.74 & 67.84 & 47.75 \\

        \midrule

        Vanilla G-DINO~\cite{gdino_eccv2024}
        & Swin-T+BERT
        & 81.58 & 81.07 & 79.44 & 76.18 & 71.58 \\

        Vanilla G-DINO w/ Text Corr.
        & Swin-T+BERT
        & 82.83 & 81.88 & 80.43 & 79.36 & 75.72 \\

        Vanilla G-DINO w/ Box Corr.
        & Swin-T+BERT
        & 83.06 & 82.35 & 80.82 & 79.18 & 76.11 \\

        \textbf{Vanilla G-DINO w/ ALL (RG-DINO)}
        & Swin-T+BERT
        & \textbf{83.76} & \textbf{82.55} & \textbf{81.19} &
        \textbf{80.46} & \textbf{77.98} \\

        \bottomrule
\end{tabular}
}
\end{table*}
\setlength{\tabcolsep}{1.4pt}

\setlength{\tabcolsep}{3pt}
\begin{table}[t]
\centering
\caption{Robustness comparison using Real-world noisy RefCOCO/+/g.
    All results are reported using $\mathrm{Pr}@0.5$ (\%).
    The best results are highlighted in bold.}
\label{table:real_world_noise}
\renewcommand{\arraystretch}{1.2}
\renewcommand{\tabcolsep}{4pt}
\resizebox{\linewidth}{!}{
\begin{tabular}{lccccc}
        \toprule
        \multirow{2}{*}{Method} & \multicolumn{2}{c}{RefCOCO} & \multicolumn{2}{c}{RefCOCO+} & RefCOCOg \\
         & testA & testB & testA & testB & test \\
        \midrule

        Noisy G-DINO & 57.12 & 47.62 & 37.11 & 30.72 & 38.22 \\

        Noisy G-DINO w/ Text Corr. & 57.95 & \textbf{49.79} & 39.08 & 29.87  & 38.53 \\

        Noisy G-DINO w/ Box Corr. & 57.71 & 49.21 & 37.78 & \textbf{31.13} & 38.38 \\

        Noisy G-DINO w/ ALL & \textbf{58.06} & 49.68 & \textbf{39.21} & 30.84 & \textbf{39.52} \\
        \midrule

        Clean G-DINO & 58.19 & 48.83 & 39.14 & 29.72 & 38.85 \\
        \bottomrule
\end{tabular}
}
\end{table}
\setlength{\tabcolsep}{1.4pt}

\subsection{Datasets and Implementation Details}
\label{sec:exp_setup}

\paragraph{Datasets}
We conduct three main experiments across ten Visual Grounding datasets to systematically evaluate the robustness and generalizability of RG-DINO.

\textit{Different Noise Ratios.}
We adopt DIOR-RSVG~\cite{diorrsvg_tgrs2023} to evaluate model robustness under varying levels of mixed label noise, ranging from 0\% to 40\%.

\textit{Real-World Noise.}
We employ the original RefCOCO/+/g datasets and their manually reviewed counterparts~\cite{refl4_cvprw2025}. The original datasets contain naturally occurring annotation errors introduced during human annotation, while their reviewed counterparts provide a cleaner reference, enabling robustness evaluation under real-world label noise.

\textit{Different Domains.}
We conduct experiments on seven VG benchmarks spanning six specialized domains, including DIOR-RSVG~\cite{diorrsvg_tgrs2023}, OPT-RSVG~\cite{optrsvg_tgrs2024}, AerialVG~\cite{aerialvg_iccv2025}, RefPath~\cite{refpath_MICCAI2025}, gRef-CW~\cite{grefCW_eccv2026}, RefGrasp~\cite{refgrasp_TASE2026}, and SOREC~\cite{sorec_iccv2025}, to verify the effectiveness and cross-domain applicability of RG-DINO under noisy supervision.

\paragraph{Implementation Details}
RG-DINO is implemented within the MMDetection framework~\cite{mmdetection_2019_arXiv}, using its implementation of Grounding DINO~\cite{gdino_eccv2024} as the vanilla baseline. Both Grounding DINO and RG-DINO are trained for five epochs under identical optimization settings. For comparison with task-specific VG models, we reproduce PolyFormer~\cite{polyformer_cvpr2023} and LQVG~\cite{lqvg_tgrs2024}, training both models for 100 epochs following their respective training protocols. For MLLM-based VG models, including Qwen3.5-VL-4B~\cite{qwen3vl_arxiv2025}, WeDetect-4B~\cite{wedetect_cvpr2026}, and GroundingPI~\cite{groundingpi_arxiv2026}, we perform LoRA-based supervised fine-tuning for one epoch using the SWIFT framework.\footnote{Additional implementation details, training configurations, and hyperparameter settings are provided in Appendix Section~V.}

\paragraph{Evaluation Metrics}
Following the evaluation protocol commonly adopted on DIOR-RSVG~\cite{diorrsvg_tgrs2023}, we report
$\mathrm{Pr}@\tau$ at IoU thresholds
$\tau\in\{0.5,0.6,0.7,0.8,0.9\}$,
together with mean Intersection over Union (mIoU) and cumulative IoU (cIoU).
Unless otherwise specified, $\mathrm{Pr}@0.5$ is used as the primary metric for robustness analysis.

\subsection{Main Results}
\label{sec:main_results}

\paragraph{Results under Different Noise Ratios}
We first conduct the main comparison on DIOR-RSVG under progressively increasing mixed-noise ratios.
Table~\ref{table:main_results_dior_rsvg} reports the $\mathrm{Pr}@0.5$ results under clean supervision and noise ratios ranging from $10\%$ to $40\%$.
\textit {Although some MLLM-based grounders achieve competitive performance under clean supervision, their performance deteriorates substantially when the training annotations become corrupted}.
For example, GroundingPI achieves $81.65\%$ under clean supervision, but drops to only $47.75\%$ under $40\%$ mixed noise.
Qwen3.5-VL-4B exhibits a similar trend, decreasing from $80.27\%$ to $50.82\%$.
This indicates that strong multimodal capacity under clean supervision does not necessarily translate into robustness against corrupted grounding annotations.
\textit{By contrast, specialized grounding architectures generally exhibit more stable behavior under noisy supervision.}
In particular, Vanilla Grounding DINO decreases from $81.58\%$ to $71.58\%$ under $40\%$ noise, showing substantially smaller degradation than the strongest MLLM baselines.
Nevertheless, a $10.00$-point performance drop remains, confirming that the original model is still considerably affected by noisy text and inaccurate boxes.
Finally, the proposed correction mechanisms consistently improve robustness across different noise levels.
Introducing only Prior-Guided Text Correction increases $\mathrm{Pr}@0.5$ from $71.58\%$ to $75.72\%$ under $40\%$ noise.
When all components are integrated, RG-DINO achieves $77.98\%$, outperforming Vanilla Grounding DINO by $6.40$ percentage points under the same noise level.

\setlength{\tabcolsep}{3pt}
\begin{table*}[t]
\centering
\caption{Coss-domain robustness comparison under mixed label noise. Results are reported using Pr@0.5 (\%). The Vanilla denotes Grounding DINO.}
\label{table:cross_domain_results}
\renewcommand{\arraystretch}{1.2}
\renewcommand{\tabcolsep}{4pt}
\resizebox{1.0\linewidth}{!}{
\begin{tabular}{lccccccccc}
        \toprule
        \multirow{3}{*}{Dataset}
        & \multicolumn{3}{c}{Clean}
        & \multicolumn{3}{c}{20\% Noise}
        & \multicolumn{3}{c}{40\% Noise} \\
        \cmidrule(lr){2-4}
        \cmidrule(lr){5-7}
        \cmidrule(lr){8-10}
        &
        \multirow{2}{*}{Vanilla} & \multicolumn{2}{c}{Ours} &
        \multirow{2}{*}{Vanilla} & \multicolumn{2}{c}{Ours} &
        \multirow{2}{*}{Vanilla} & \multicolumn{2}{c}{Ours} \\
        \cmidrule(lr){3-4}
        \cmidrule(lr){6-7}
        \cmidrule(lr){9-10}
        &
        & w/ Text Corr. & w/ All &
        & w/ Text Corr. & w/ All &
        & w/ Text Corr. & w/ All \\
        
        \midrule
        DIOR-RSVG & 81.58 & 82.83 & \textbf{83.76} & 
        79.44 & 80.43 & \textbf{81.19} & 
        71.58 & 75.72 & \textbf{77.98} \\
        OPT-RSVG & 76.80 & 79.06 & \textbf{80.86} & 
        69.90 & 72.85 & \textbf{74.27} & 
        55.39 & 63.71 & \textbf{69.58} \\
        AerialVG & 50.12 & 50.78 & \textbf{50.85} & 
        44.00 & 45.45 & \textbf{47.66} & 
        36.94 & 38.73 & \textbf{41.86} \\
        RefPath & 85.62 & 88.15 & \textbf{89.12} & 
        81.89 & 86.07 & \textbf{86.94} & 
        79.43 & 85.02 & \textbf{86.36} \\
        gRef-CW & 81.55 & 83.31 & \textbf{83.54} & 
        77.89 & 82.00 & \textbf{82.32} & 
        73.43 & 75.83 & \textbf{77.73} \\
        RefGrasp & 90.58 & 93.97 & \textbf{96.85} & 
        83.48 & 86.16 & \textbf{95.31} & 
        80.33 & 83.42 & \textbf{93.68} \\
        SOREC & 36.61 & 53.28 & \textbf{60.09} & 
        33.01 & 44.00 & \textbf{56.96} & 
        10.57 & 33.07 & \textbf{41.65} \\
        \bottomrule
\end{tabular}
}
\end{table*}
\setlength{\tabcolsep}{1.4pt}

\begin{table*}[t]
\centering
\caption{Ablation studies of the proposed RG-DINO on DIOR-RSVG.
Experiments are conducted under 40\% mixed noise.}
\label{tab:overall_ablation}

\small
\setlength{\tabcolsep}{4pt}
\renewcommand{\arraystretch}{1.05}

\begin{minipage}[t]{0.32\textwidth}
\centering
\textbf{(a) Major components}

\vspace{1mm}

\begin{tabular}{ccc|ccc}
\toprule
PTC & CV & PBC & Pr@0.5 & mIoU & cIoU \\
\midrule
$\times$ & $\times$ & $\times$ & 71.58 & 57.68 & 67.26 \\
$\checkmark$ & $\checkmark$ & $\times$ & 75.72 & 62.90 & 70.99 \\
$\times$ & $\times$ & $\checkmark$ & 76.11 & 64.16 & 72.68 \\
\rowcolor{gray!20} $\checkmark$ & $\checkmark$ & $\checkmark$ & 77.98 & 63.69 & 71.76 \\
\bottomrule
\end{tabular}
\end{minipage}
\hfill
\begin{minipage}[t]{0.32\textwidth}
\centering
\textbf{(b) Number of visual priors}

\vspace{1mm}

\begin{tabular}{c|ccc}
\toprule
$K_v$ & Pr@0.5 & mIoU & cIoU \\
\midrule
10  & 77.42 & 63.60 & 71.53 \\
\rowcolor{gray!20} 50  & 77.98 & 63.69 & 71.76 \\
100 & 77.52 & 63.33 & 72.18 \\
500 & 77.21 & 63.87 & 71.72 \\
\bottomrule
\end{tabular}
\end{minipage}
\hfill
\begin{minipage}[t]{0.32\textwidth}
\centering
\textbf{(c) Interaction depth}

\vspace{1mm}

\begin{tabular}{c|ccc}
\toprule
$L_P$ & Pr@0.5 & mIoU & cIoU \\
\midrule
1 & 77.18 & 62.90 & 71.32 \\
3 & 77.82 & 63.32 & 71.51 \\
\rowcolor{gray!20} 6 & 77.98 & 63.69 & 71.76 \\
\bottomrule
\end{tabular}
\end{minipage}

\vspace{3mm}

\begin{minipage}[t]{0.32\textwidth}
\centering
\textbf{(d) Causal verification}

\vspace{1mm}

\begin{tabular}{cc|ccc}
\toprule
$\mathcal{L}_{\mathrm{CV}}^{O}$ &
$\mathcal{L}_{\mathrm{CV}}^{M}$ &
Pr@0.5 & mIoU & cIoU \\
\midrule
$\times$ & $\times$ & 77.06 & 63.65 & 71.97 \\
$\checkmark$ & $\times$ & 77.31 & 63.63 & 72.19 \\
$\times$ & $\checkmark$ & 77.54 & 64.19 & 71.90 \\
\rowcolor{gray!20} $\checkmark$ & $\checkmark$ & 77.98 & 63.69 & 71.76 \\
\bottomrule
\end{tabular}
\end{minipage}
\hfill
\begin{minipage}[t]{0.32\textwidth}
\centering
\textbf{(e) Box fusion ratio}

\vspace{1mm}

\begin{tabular}{c|ccc}
\toprule
$\alpha$ & Pr@0.5 & mIoU & cIoU \\
\midrule
0.0 & 77.05 & 63.42 & 71.36 \\
0.3 & 77.57 & 63.74 & 72.32 \\
\rowcolor{gray!20} 0.7 & 77.98 & 63.69 & 71.76 \\
1.0 & 75.34 & 59.34 & 68.62 \\
\bottomrule
\end{tabular}
\end{minipage}
\hfill
\begin{minipage}[t]{0.32\textwidth}
\centering
\textbf{(f) Bag proposal refinement}

\vspace{1mm}

\begin{tabular}{c|ccc}
\toprule
Refinement & Pr@0.5 & mIoU & cIoU \\
\midrule
$\times$ & 76.12 & 62.74 & 69.79 \\
\rowcolor{gray!20} $\checkmark$ & 77.98 & 63.69 & 71.76 \\
\bottomrule
\end{tabular}
\end{minipage}

\end{table*}

\paragraph{Results on Real-world Label Noise}
Beyond synthetically corrupted annotations, we further evaluate RG-DINO under naturally occurring label noise using RefCOCO/+/g and their manually reviewed counterparts~\cite{refl4_cvprw2025}. Specifically, the noisy and clean training settings use the original and manually reviewed validation sets for training, respectively, while both are evaluated on the same reviewed test sets to eliminate the influence of erroneous test annotations. As shown in Table~\ref{table:real_world_noise}, training with the original annotations generally results in inferior grounding accuracy compared with reviewed supervision. Under the same noisy training setting, RG-DINO outperforms vanilla Grounding DINO by 0.94, 2.06, 2.10, 0.12, and 1.30 percentage points on RefCOCO testA, RefCOCO testB, RefCOCO+ testA, RefCOCO+ testB, and RefCOCOg test, respectively. More notably, despite being trained with naturally noisy annotations, RG-DINO surpasses Grounding DINO trained with manually reviewed annotations on four out of five test splits. These results demonstrate the effectiveness of RG-DINO in learning reliable vision--language correspondence from real-world noisy annotations without requiring additional manual annotation correction.

\paragraph{Results on Different Domains}
We further evaluate RG-DINO on
OPT-RSVG, AerialVG, RefPath, gRef-CW, RefGrasp, and SOREC
to investigate whether the proposed correction strategy generalizes across different domains.
As shown in Table~\ref{table:cross_domain_results}, RG-DINO consistently improves robustness over Vanilla Grounding DINO under clean, $20\%$, and $40\%$ mixed noise settings.
The improvements are observed across satellite, UAV, medical, agricultural, robotic/industrial, and autonomous-driving scenarios, demonstrating that the proposed method is not tailored to a particular visual domain or noise distribution.

\begin{figure*}[t]
    \centering
    \includegraphics[width=\textwidth]{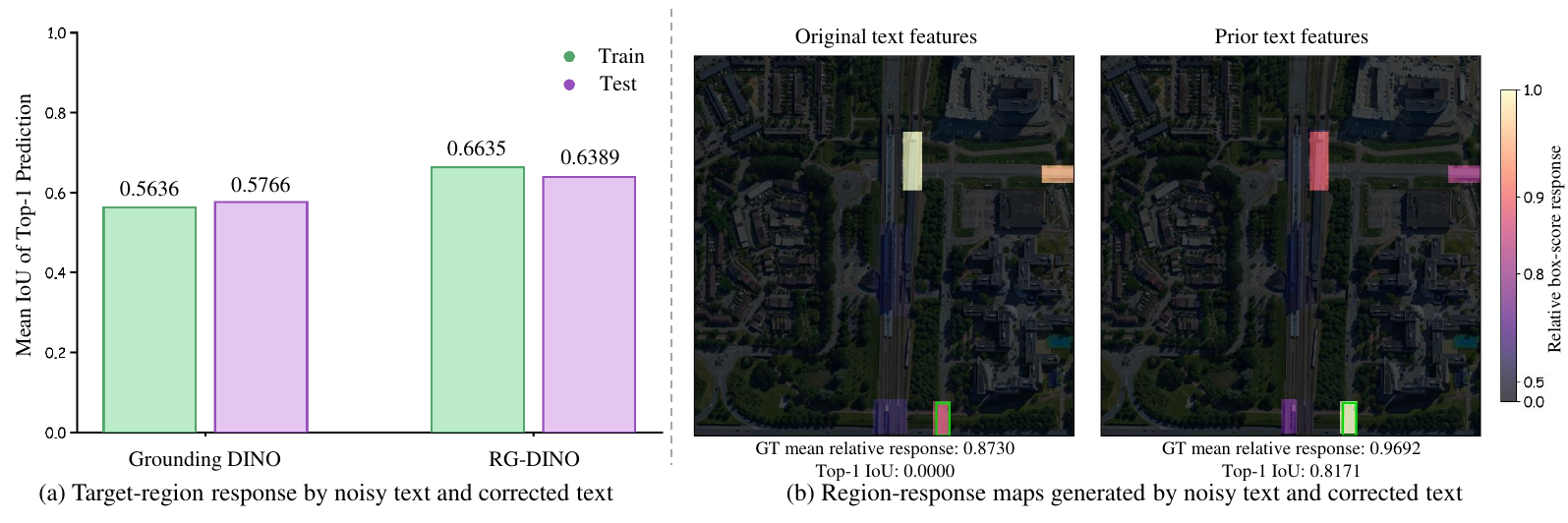}
    \caption{
    Visualization of Prior-Guided Text Correction.
    (a) Quantitative comparison of the average target-region response.
    (b) Region-response maps generated by noisy text and corrected text.
    }
    \label{fig:text_response}
\end{figure*}

\begin{figure*}[t]
    \centering
    \includegraphics[width=\textwidth]{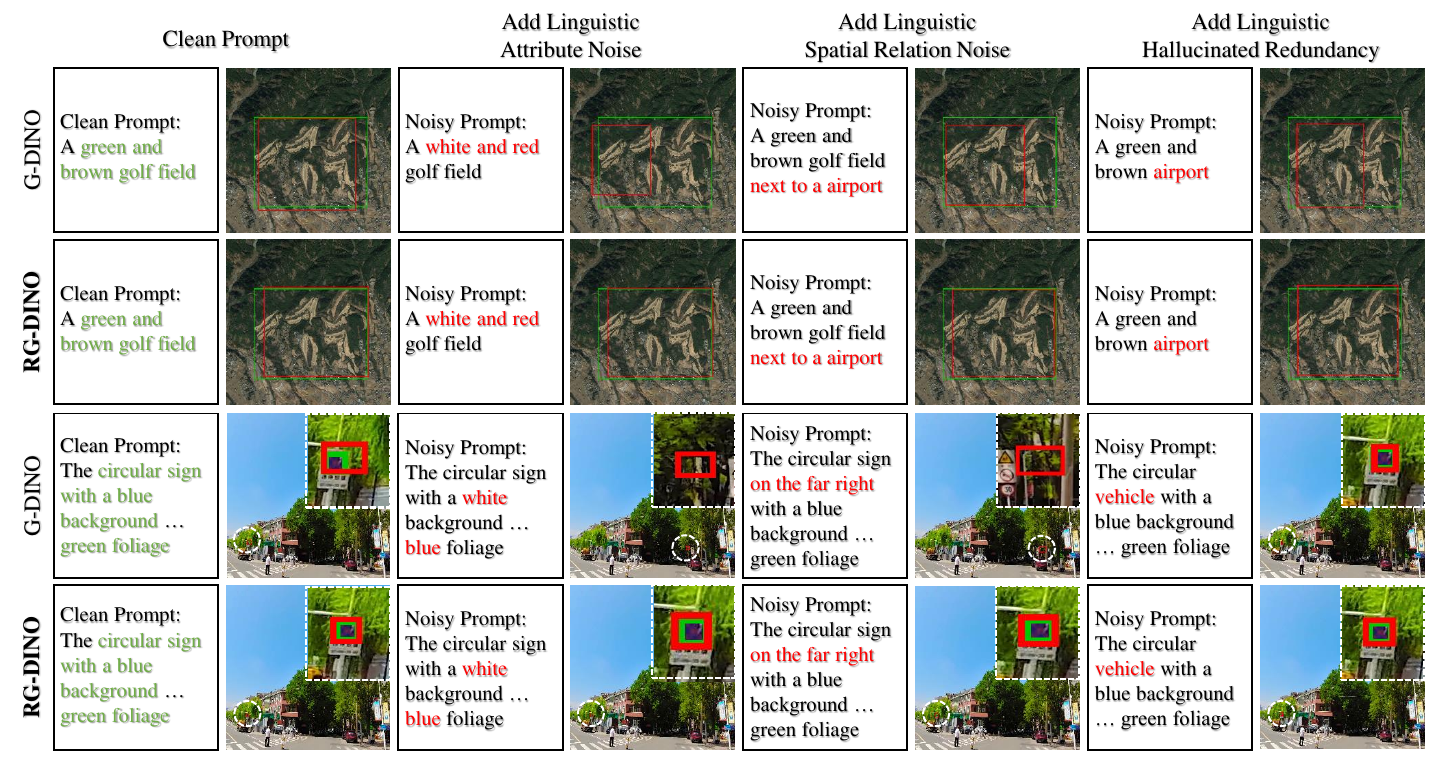}
    \caption{
    Qualitative comparison under progressive linguistic corruption during inference. From left to right, the four column groups present the grounding results of vanilla Grounding DINO and RG-DINO under clean referring expressions and after introducing Linguistic Attribute Noise, Linguistic Spatial Relation Noise, and Linguistic Hallucinated Redundancy.
    }
    \label{fig:prompt_noisy}
\end{figure*}

\subsection{Ablation Studies}
\label{sec:ablation}

All ablation experiments are conducted on DIOR-RSVG under $40\%$ mixed noise, providing a challenging setting for evaluating robustness. We investigate the contributions of the main components of RG-DINO as well as several key designs in PTC and PBC. The results are summarized in Table~\ref{tab:overall_ablation}.

\paragraph{Effectiveness of Individual Components}
We first evaluate the contributions of linguistic and localization correction. As shown in Table~\ref{tab:overall_ablation}(a), the baseline achieves $71.58\%$ Pr@0.5. Introducing the text-correction branch with PTC and CV improves it to $75.72\%$, a gain of $4.14$ points, demonstrating the effectiveness of visual-prior-guided linguistic correction. PBC alone achieves $76.11\%$, improving the baseline by $4.53$ points and confirming the benefit of refining noisy bounding boxes. Combining all components further increases Pr@0.5 to $77.98\%$, yielding an overall improvement of $6.40$ points. These results indicate that linguistic and localization correction address complementary sources of label corruption.

\paragraph{Number of Visual Prior Queries}
PTC relies on object candidates retrieved by the Grounding DINO encoder as visual priors. We vary the number of visual prior queries as $K_v\in\{10,50,100,500\}$. As shown in Table~\ref{tab:overall_ablation}(b), increasing $K_v$ from $10$ to $50$ improves Pr@0.5 from $77.42\%$ to $77.98\%$, whereas further increasing the number of candidates provides no additional benefit. This suggests that too few candidates may provide insufficient visual evidence, while a large candidate set can introduce irrelevant regions into text correction. We therefore adopt $K_v=50$ by default, which achieves the best Pr@0.5 with balanced localization performance.

\paragraph{Depth of Prior-Guided Interaction}
We further study the depth of the prior-guided interaction module by setting $L_P\in\{1,3,6\}$. As reported in Table~\ref{tab:overall_ablation}(c), increasing the interaction depth consistently improves performance, with Pr@0.5 increasing from $77.18\%$ at one layer to $77.82\%$ at three layers and $77.98\%$ at six layers. A deeper interaction allows the learnable prior tokens to progressively integrate source-text semantics and candidate-region evidence, resulting in more robust textual representations. Accordingly, we use $L_P=6$ in the final model.

\paragraph{Effect of Causal Verification}
We next investigate the two constraints in Causal Verification. $\mathcal{L}_{\mathrm{CV}}^{O}$ constrains the corrected representation relative to the original noisy-text branch, while $\mathcal{L}_{\mathrm{CV}}^{M}$ verifies its dependence on target-related visual priors through visual intervention. As shown in Table~\ref{tab:overall_ablation}(d), using either constraint individually improves Pr@0.5 from $77.06\%$ to $77.31\%$ and $77.54\%$, respectively. Combining both constraints further improves it to $77.98\%$, supporting their complementary roles in encouraging effective and visually grounded text correction.

\begin{figure*}[t]
    \centering
    \includegraphics[width=\textwidth]{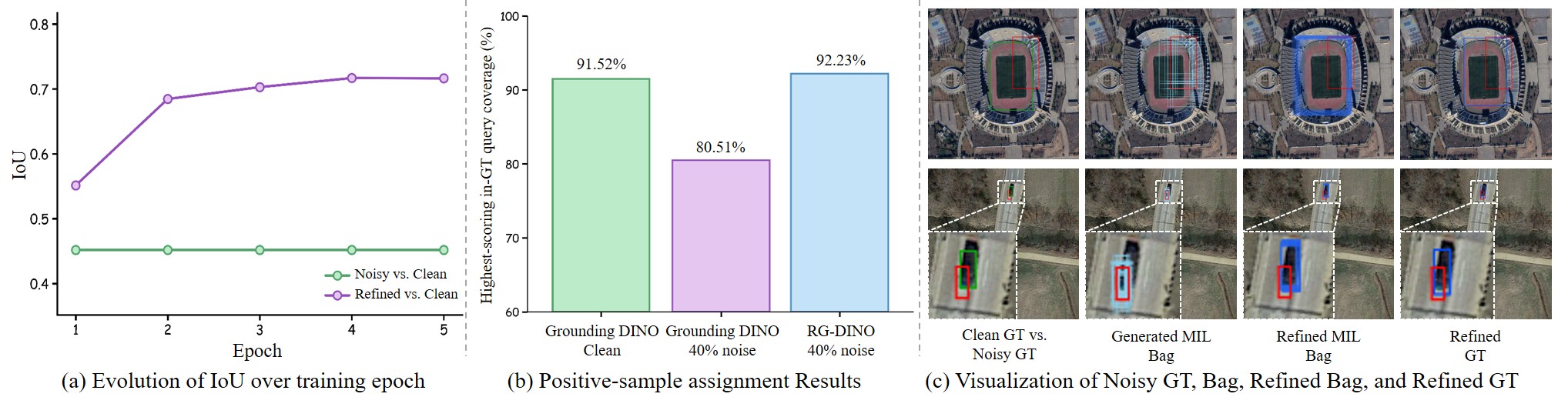}
    \caption{
    Analysis of Prior-Guided Box Correction.
    (a) Evolution of IoU between the refined boxes and clean/noisy annotations over training epochs.
    (b) The positive-sample assignment between vanilla G-DINO and our RG-DINO. 
    (c) Qualitative examples of noisy annotations, refined boxes, and clean boxes.
    }
    \label{fig:box_evolution}
\end{figure*}

\paragraph{Box Fusion Ratio}
PBC generates the corrected target by interpolating the MIL-refined box $b^{MIL}$ with the original noisy annotation $\widetilde b$:
\begin{equation}
    \widehat b
    =
    (1-\alpha)\widetilde b
    +
    \alpha b^{MIL}.
\end{equation}
We evaluate $\alpha\in\{0.0,0.3,0.7,1.0\}$ in Table~\ref{tab:overall_ablation}(e). Increasing $\alpha$ from $0$ to $0.7$ progressively improves Pr@0.5 from $77.05\%$ to $77.98\%$, whereas fully relying on the MIL prediction ($\alpha=1$) causes a clear degradation to $75.34\%$. This indicates that retaining part of the original annotation helps suppress potential prediction drift while still benefiting from localization correction. Notably, the competitive result at $\alpha=0$ also shows that the auxiliary one-to-many assignment itself improves supervision utilization, while the further gain obtained with $\alpha=0.7$ demonstrates the additional benefit brought by MIL-refined targets. We therefore adopt $\alpha=0.7$ in the final model.

\paragraph{Effect of Bag Proposal Refinement}
Finally, we evaluate the proposal-refinement operation in PBC. Before MIL selection, candidate proposals are geometrically calibrated toward the prediction-derived localization prior, providing more reliable candidates for subsequent instance selection. As shown in Table~\ref{tab:overall_ablation}(f), removing this operation results in $76.12\%$ Pr@0.5, $62.74\%$ mIoU, and $69.79\%$ cIoU. With proposal refinement, the corresponding results increase to $77.98\%$, $63.69\%$, and $71.76\%$, respectively. The consistent improvements confirm that prediction-derived priors effectively guide proposal correction and provide higher-quality candidates for MIL-based box refinement.

\subsection{Visualization and Analysis}
\label{sec:visualization}

Beyond quantitative evaluation, we provide three groups of visualizations to further understand how RG-DINO corrects noisy supervision. \footnote{More visualization across different datasets are provided in Appendix Section~VI.}

\paragraph{Does PTC Actually Correct Linguistic Representations?}
Fig.~\ref{fig:text_response} compares the region responses produced by the original noisy and prior-guided corrected textual representations. The corrected representations exhibit stronger responses around the intended targets while suppressing responses to semantically inconsistent regions. Quantitatively, the average target-region response increases from 57.66\% to 63.89\% after text correction, indicating that PTC improves visual--linguistic correspondence.
Furthermore, to examine the robustness of the learned representations, we introduce Linguistic Attribute Noise, Linguistic Spatial Relation Noise, and Linguistic Hallucinated Redundancy into clean referring expressions during inference. As illustrated in Fig.~\ref{fig:prompt_noisy}, vanilla Grounding DINO frequently produces incorrect predictions under different types of linguistic noise, whereas RG-DINO maintains reliable target localization in the illustrated examples.

\paragraph{Does PBC Provide Cleaner and More Reliable Localization Supervision?}
We next analyze the quality of refined bounding boxes and their effect on positive-sample assignment.
As illustrated in Fig.~\ref{fig:box_evolution}(a), the IoU between the refined box $\widehat b$ and the clean annotation $b^{gt}$ progressively increases during training, indicating that prediction-guided MIL gradually moves the supervision toward the underlying clean target while retaining reasonable consistency with the noisy annotation $\widetilde b$.
Fig.~\ref{fig:box_evolution}(b) further shows that label noise reduces the positive-assignment ratio of vanilla G-DINO from 91.52\% to 80.51\%, whereas RG-DINO restores it to 92.23\% under 40\% mixed noise.
This demonstrates that PBC not only improves box quality but also provides more reliable positive supervision during training.
Representative examples in Fig.~\ref{fig:box_evolution}(c) further illustrate the correction of inaccurate locations and scales.

\begin{figure*}[t]
    \centering
    \includegraphics[width=\textwidth]{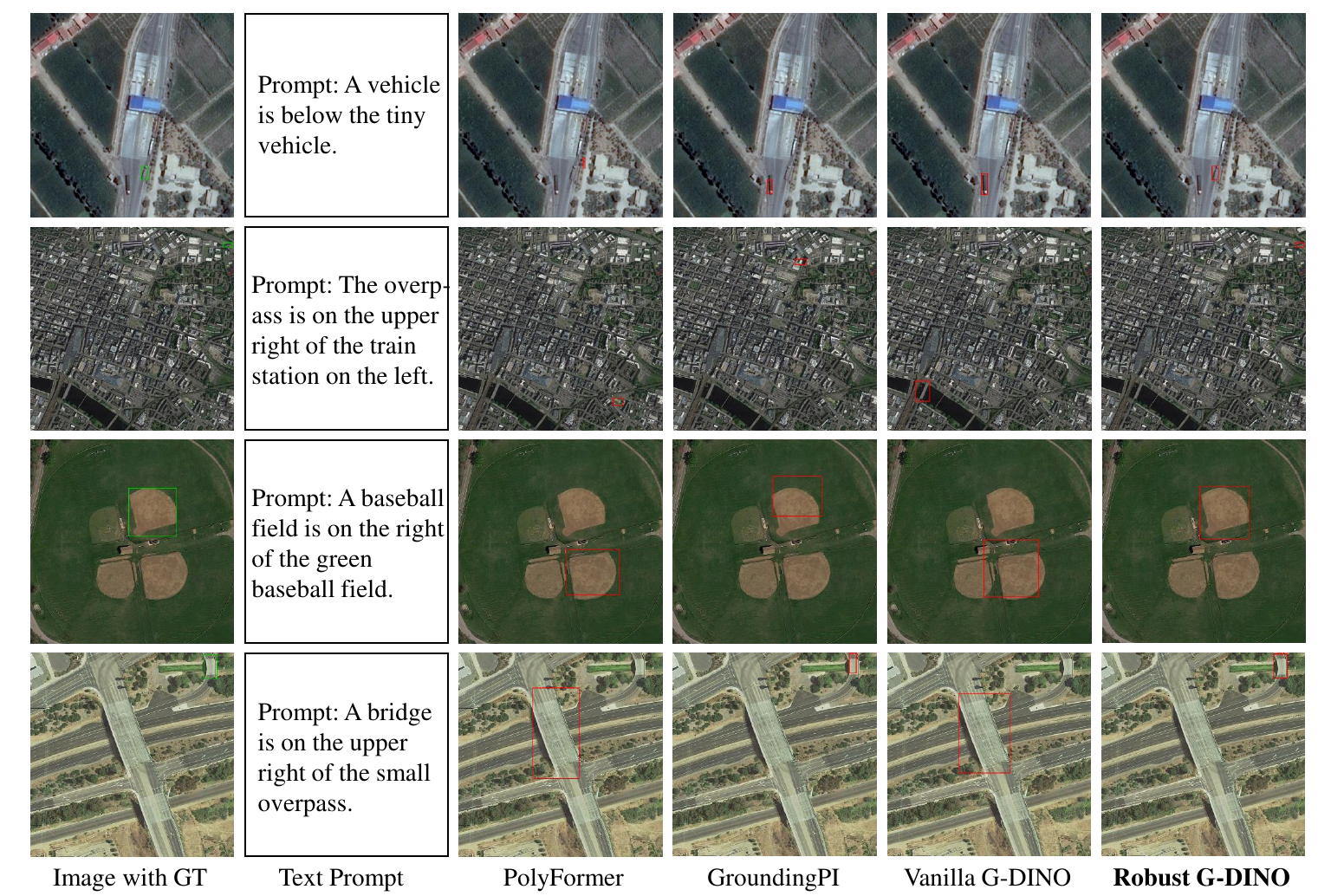}
    \caption{
    Qualitative comparison under $40\%$ mixed-noise training.
    From left to right: input image and expression, PolyFormer, GroundingPI,
    Vanilla Grounding DINO, and RG-DINO.
    Green boxes denote the ground truth and red boxes denote model predictions.
    }
    \label{fig:qualitative_comparison}
\end{figure*}

\paragraph{Qualitative Grounding Results under Severe Noise}
Finally, Fig.~\ref{fig:qualitative_comparison} compares the predictions of
PolyFormer, GroundingPI, Grounding DINO, and our RG-DINO under $40\%$ mixed-noise training.
Although all methods are evaluated on clean test expressions, models trained with noisy supervision frequently exhibit localization drift or select semantically related but incorrect objects.
This phenomenon is particularly evident when the expression contains fine-grained attributes or spatial relations.
In contrast, RG-DINO more consistently preserves the correspondence between the referring expression and the target object, demonstrating the effectiveness of jointly correcting linguistic and localization supervision.

\section{Discussion and Limitations}
\label{discussion}

In this work, we systematically investigate Visual Grounding amidst Label Noise from three perspectives: noise formulation, robustness benchmarking, and noise-resilient model design. 
Our benchmark reveals that corrupted linguistic descriptions and inaccurate localization annotations can substantially affect the learning behavior of existing grounders. 
To alleviate these issues, RG-DINO exploits prediction-derived visual priors to implicitly correct noisy textual representations and bounding-box supervision.
Beyond the quantitative results, we further discuss three fundamental questions regarding the motivation, design choices, and limitations of this study.

\textit{-- How closely does simulated label noise reflect real-world annotation noise?}

The simulated label noise in our benchmarks reflects representative annotation errors observed in existing VG datasets~\cite{refl4_cvprw2025,sorec_iccv2025}. In particular, our MLLM-based linguistic noise generation is closely related to existing semi-automatic annotation pipelines, where MLLMs are employed to generate referring expressions (as shown in Fig.~\ref{fig:real_world_noise_dataset}(a)). Limited domain expertise and insufficient understanding of complex visual contexts may lead to incorrect attributes, inaccurate spatial relations, and hallucinated descriptions during this process. Our constructed benchmarks thus capture realistic forms of annotation corruption while enabling controlled analysis of their effects on grounding models. Nevertheless, real-world noise often exhibits more complex, instance-dependent and domain-specific distributions, with different types of errors potentially being correlated. While our experiments on naturally noisy RefCOCO/+/g further complement the simulated benchmarks, future work could investigate domain-specific annotation error patterns to develop more realistic noise modeling and generation strategies.

\textit{-- Why do we not explicitly generate clean referring expressions?}

An intuitive solution is to employ an additional MLLM to rewrite noisy expressions, but this introduces substantial computational and deployment costs and does not necessarily guarantee reliable correction. In fact, linguistic noise itself may originate from VLM-assisted annotation when the model lacks sufficient domain knowledge or misinterprets complex scenes, so repeatedly relying on another generative model may introduce new hallucinations rather than form a reliable correction loop. Instead, RG-DINO performs implicit correction directly in the representation space, using image-derived candidate priors to recalibrate noisy textual features. Moreover, Causal Verification encourages the refined representation to genuinely depend on useful visual evidence, making the proposed correction mechanism lightweight, plug-and-play, and more suitable for large-scale noisy grounding training.

\textit{-- What are the limitations of Robust Grounding DINO?}

RG-DINO relies on prediction-derived priors, and therefore assumes that the underlying grounder retains a certain level of visual and localization capability under noisy supervision. When pretrained knowledge is unavailable, the model is insufficiently trained, or the noise level becomes extremely severe, unreliable candidate or box priors may weaken the effectiveness of both text and box correction.  Future work may therefore explore uncertainty-aware prior selection, progressive correction strategies, and naturally noisy Visual Grounding benchmarks with explicit and interpretable annotation correction. \footnote{Detailed failure cases are provided in Appendix Section~VII.}

\section{Conclusion}
\label{conclusion}
In this work, we systematically investigate Visual Grounding amidst Label Noise, moving beyond the conventional assumption of reliable training annotations. By establishing a unified noise taxonomy and multi-domain noisy benchmarks, we provide a systematic foundation for studying robust grounding under imperfect supervision. Furthermore, we propose Robust Grounding DINO (RG-DINO), which leverages the model's own visual priors to correct corrupted linguistic and localization supervision rather than passively fitting noisy annotations. Extensive experiments across diverse domains and noise settings demonstrate the effectiveness of this learning paradigm. While RG-DINO remains dependent on the reliability of its visual priors, future research could explore more reliable prior acquisition and progressive correction under increasingly challenging supervision. Ultimately, this work encourages a shift in Visual Grounding from pursuing higher accuracy with carefully curated annotations toward learning reliable vision--language correspondence from imperfect real-world supervision.

\section*{Acknowledgments}
This research was supported by the National Key Research and Development Program under Grant 2026YFE0108400 and the National Natural Science Foundation of China under Grant 62271355.

\bibliographystyle{IEEEtran}
\bibliography{chang,jinwang,zhu,zhu_rgdino}

\vfill

\end{document}